%% file: main.tex
\documentclass[10pt,twocolumn]{article}
\usepackage[a4paper,margin=1.8cm]{geometry}
\usepackage[T1]{fontenc}\usepackage[utf8]{inputenc}\usepackage{lmodern,microtype,amsmath,booktabs,array,graphicx,xcolor}
\usepackage{tikz}\usetikzlibrary{arrows.meta,positioning}\usepackage{pgfplots}\pgfplotsset{compat=1.17}\usepackage[numbers,sort&compress]{natbib}\usepackage[hidelinks]{hyperref}
\newcommand{\agent}{\mbox{RoSTA-0.1}}
\newcommand{\pend}[1]{\textcolor{red!75!black}{\small\itshape[pending: #1]}}
\IfFileExists{results.tex}{\input{results}}{\newcommand{\ResMain}{\pend{clean passes of 12, exact 95\,\% interval}}\newcommand{\ResStages}{\pend{scenes that reached each stage; vetoes}}\newcommand{\ResCost}{\pend{decisions, time}}\newcommand{\ResGuard}{\pend{number of such refusals in the 12 runs}}\newcommand{\ResFreeze}{\pend{date of the freeze and file hashes}}\newcommand{\PassCaption}{This is a \emph{development} scene (990072, version~u), shown to explain the task; it is not an evaluation result.}}
\IfFileExists{results_text.tex}{\input{results_text}}{\newcommand{\ResFail}{\pend{where and why runs failed}}\newcommand{\ResFailLong}{\pend{description of each failed run}}\newcommand{\Conclusion}{\pend{one paragraph, after the results, in the direction they take}}}
\input{authorinfo}
\title{\agent: Embodying an AI Agent in a Surgical Robot\\[2pt] \large Needle Driving in Simulated Suturing Without Task Training}
\author{\AuthorList}\date{\PaperDate}
\begin{document}\maketitle
\begin{abstract}
Can a general-purpose AI agent, given a surgical robot as its body, take the role of the surgeon without being trained to suture? We gave a multimodal model with frozen weights the controls of a surgical console and command of both arms of a simulated surgical robot, and tested whether it can perform the central part of suturing by itself: a complete needle pass, from picking up the needle through both wound lips to extraction. The agent, \agent{} (Robotic Surgical Task Agent), looks at stereo endoscope pictures, measures by pointing and writes its own trajectories as mathematics: the six-degree-of-freedom motion and jaw opening of both instruments as continuous functions of time. To pierce tissue, it turns the needle about the centre of the circle fitted to its own marks. The agent is not told where the needle or the tissue is and calls no trained skill. It receives written instructions with rules from development and a worked example in numbers; safety checks can refuse a motion. The simulator, with two da Vinci Research Kit arms, was built from endoscope video and instrument-sensor recordings of human suturing on a phantom. During development, lessons from failures were written into the instructions, tools and checks. Of four versions of this written experience run on the same three new scenes, the earliest completed all twelve steps on none and the two latest on all three, but only one of the twelve runs was clean. In the evaluation, with scenes, budget and scoring fixed beforehand, on 12 other new scenes, one attempt each, \agent{} completed all twelve steps on 9 and a clean pass, without any safety violation, on 6 (50\,\%; exact 95\,\% interval 21--79\,\%). The other runs exceeded limits on thread or steel contact, lost or misread the needle, or held it at too large an angle. The study covers one model and one rule-based simulator and does not show performance on a physical robot.
\end{abstract}

\section{Introduction}
Suturing is a standard test of surgical autonomy because it chains many contacts: a curved needle has to be grasped squarely, passed between instruments, turned through tissue along its own arc, released and caught again on the far side. Current systems reach parts of this chain by learning from robot demonstrations \cite{a2407_12998,a2510_20965,a2604_21017} or with engineered perception, planning and recovery \cite{a2404_05151,a2510_25768}. On hardware the full chain is still hard: the best policy in the SutureBot benchmark completed 3 of 10 end-to-end trials \cite{a2510_20965}, and in a later study a foundation policy completed 5 of 20 while the same type of policy (ACT) as the earlier best completed none of 20 there \cite{a2604_21017}.

Another route has opened outside surgery. A general-purpose model that is given images, tools and a code interface can operate a robot without training for it \cite{a2209_07753,a2607_11119,a2610_02459}, and the program around the model, its \emph{harness}, strongly affects the result \cite{a2611_16009,a2612_39739}. In surgical robotics, language models have generated motions for needle lift and handover \cite{a2405_05226}, built debridement skills on a physical dVRK \cite{a2609_34823}, controlled a robotic ultrasound probe \cite{a2612_37225} and written policies for needle picking and handover in simulation \cite{a2612_23756}. None of these reports an agent that takes a needle through tissue and out again.

We ask whether an agent that has a surgical robot as its body can take the role of the surgeon without task training: \emph{given the controls of the console and command of the robot, can a multimodal model with frozen weights complete an uninterrupted needle pass, from pick-up to extraction, on simulated scenes that were not used in development?} \emph{Without task training} means that no weight is trained or adapted for the task; each test scene is also new to the agent and attempted once. It does not mean without instructions; these contain rules from development and one worked example in numbers, taken from two model needle passes on other scenes (Section~\ref{sec:agent}). The question is about feasibility. We do not compare the agent with surgeons or trained policies, and we do not test which part of the harness is responsible.

Contributions:
\begin{itemize}\setlength\itemsep{0pt}
\item \agent{} (Robotic Surgical Task Agent), an interface and harness in which a frozen model measures by pointing in both eyes, writes bimanual six-degree-of-freedom trajectories with jaw motion as continuous functions of time, built on the needle circle it fitted itself, and proves each grasp before going on. Templates for a straight move and for a rotation about the needle axis are given; targets, axes, angles and order are chosen by the model;
\item a comparison of four versions of the written experience (instructions, tools and checks) on the same three unseen scenes, with weights, simulator and budget equal: completed passes rose from none of three to three of three, while clean passes stayed rare;
\item an evaluation without task training on 12 unseen scenes, one attempt each, with scenes, order, budget and scoring fixed beforehand, every run reported and exact intervals;
\item an account of where the agent fails: \ResFail.
\end{itemize}

\begin{figure*}[t]\centering
\IfFileExists{figs/pass.jpg}{\includegraphics[width=\textwidth]{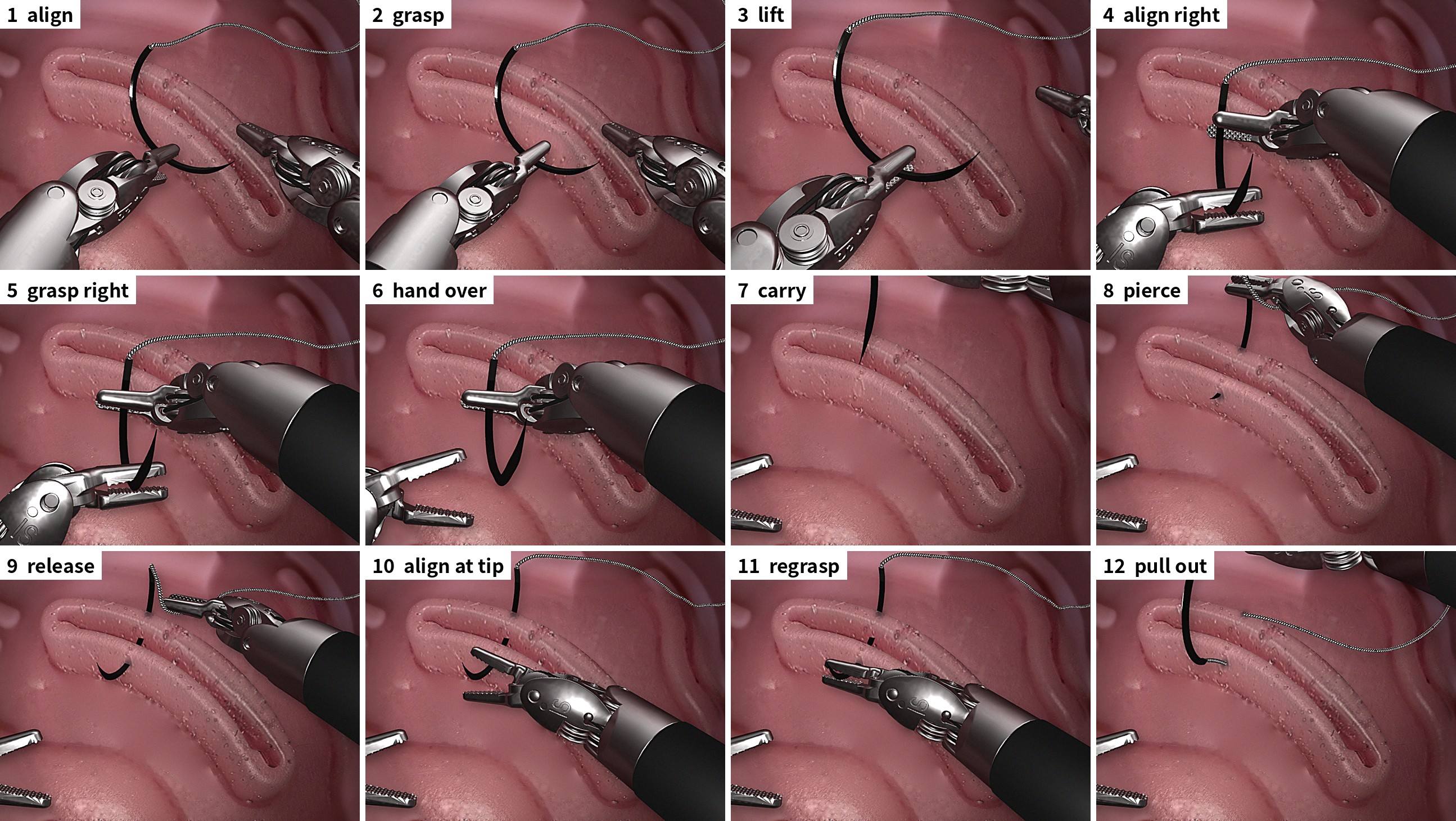}}{\pend{figure: one pass in pictures}}
\caption{One needle pass by \agent{} in the simulator, left-eye view. \PassCaption{} The pictures were drawn again at higher resolution from a replay of the recorded commands; the agent saw 960$\times$540 pixels.}\label{fig:pass}\end{figure*}

\section{Related work}
\paragraph{Autonomous suturing.} STITCH and STITCH~2.0 combine needle tracking, motion primitives and recovery on hardware \cite{a2404_05151,a2510_25768}. The Surgical Robot Transformer and SRT-H learn from demonstrations \cite{a2407_12998,a2505_10251}, and SutureBot and Open-H-Embodiment provide data and benchmarks for suturing \cite{a2510_20965,a2604_21017}. SharpSurg reports long workflows in live pigs \cite{a2612_09684}. In our own earlier work a policy trained on recordings from hand-held instruments performed appendectomy in three of four live rabbits under shared autonomy \cite{a2609_25625}. In simulation, SurgicAI and ORBIT-Surgical train policies for suturing subtasks \cite{a2406_13865,a2404_16027}, and reinforcement learning has been used with particle-based tissue \cite{a2607_27494}. These systems are trained or engineered for the task. We keep the model unchanged.
\paragraph{Agents in surgical robotics.} SuFIA was an early learning-free use of a language model for surgical subtasks; a model wrote gripper pose sequences for needle lift and handover, with object states from a perception module and no examples in the prompt \cite{a2405_05226}. On a physical dVRK it lifted the needle in 10 of 10 trials and handed it over in 5 of 10. For blood suction in simulation, a multimodal model chose what to do and a separately trained policy moved the robot \cite{a2408_07806}. AGRO-SUVIDE writes skills from one demonstration \cite{a2609_34823}. EndoRSI improves endoscope policies from physical trials \cite{a2610_13376}. SurgForge is closest to our setting: its coding agents write and refine policies in simulation, with results for needle picking (10 of 10) and handover (0 of 10 from the task description alone, 8 of 10 with one human demonstration, 10 of 10 after refining the description); it also contains a needle-driving task but reports no agent result on it \cite{a2612_23756}. \agent{} differs in the task, which continues through tissue contact to extraction, and in the mode of work: it decides during the episode from pictures, on scenes it cannot repeat.
\paragraph{Harness.} Work on harnesses varies the program around a fixed model, for example its actions, memory, monitors and checks \cite{a2611_16009,a2612_39739,a2609_20822}. Force has been fed back to frozen models in contact tasks \cite{a2611_21099}. Keeping the history of failed attempts can also harm: with small models, failure is repeated more often when the dialogue is kept \cite{a2612_41181}. We use harness elements but do not claim an effect for any of them here.

\section{Methods}
\subsection{Task and simulator}
The simulator contains two dVRK arms with needle drivers, a stereo endoscope with a 5\,mm baseline, a silicone-like pad with a wound between two raised lips, a half-circle reverse-cutting needle of radius 8.3\,mm and a braided thread. An episode begins with the needle lying on the pad and the instruments empty. It has twelve steps (Table~\ref{tab:steps}, Figure~\ref{fig:pass}).

\begin{table}[t]\centering\small\caption{The twelve steps of one needle pass.}\label{tab:steps}
\begin{tabular}{@{}rll@{}}\toprule & Step & Instrument\\\midrule
1--3 & align, grasp, lift the needle & left\\ 4--5 & align at the loading point, grasp & right\\ 6 & open and leave (handover) & left\\ 7 & carry to the entry point & right\\ 8 & pierce both lips by rotation & right\\ 9 & release & right\\ 10--11 & align at the emerged tip, regrasp & right\\ 12 & pull out along the curve & right\\\bottomrule\end{tabular}\end{table}

\paragraph{Recordings.} The simulator is modelled on 70 recordings of single needle passes on a silicone suture pad inside a laparoscopic training phantom, made on one day. \OperatorInfo{} Each recording joins two sources. The first is the picture of one monocular 30-degree laparoscope on a holder (1920$\times$1080 pixels, 60 frames per second). The second is SurgiLogger (SL), our data-acquisition device (DAQ), which is mounted on the shaft of an ordinary hand-held instrument and needs no external tracker. One unit sat on each of the two instruments and one on the laparoscope. We have described the measuring principle and its accuracy on a robot reference before \cite{a2609_25577}, and used such recordings to train a policy that was tested in live rabbits \cite{a2609_25625}. SL records acceleration and rotation rate (about 70--100 samples per second) and, by time of flight, the distance to the port, which gives the insertion depth. The units used here also carry four strain gauges on the shaft (each read about 6--8 times per second), which give the side force at the tip after a press calibration. Force along the shaft, jaw opening and heading were not measured.

\paragraph{From one eye to a stereo scene.} One picture does not fix depth. We recovered it from known sizes and from SL. (1)~\emph{Camera}: focal length and distortion come from a calibration board; the board pictures were taken six days after the recordings with the laparoscope of our robot set-up. The SL unit on the laparoscope gives the slope of its tube, and with the 30-degree optic the viewing direction. (2)~\emph{Cell}: the ports are at measured places. The instruments serve as rulers: a shaft of 5\,mm passes through a known port, and SL gives its slope and depth. With them we fitted the height of the lens and of the pad, and the known size of the pad then set the distance of the calibrated lens. (3)~\emph{Pad}: its place was fitted separately in each recording. (4)~\emph{Picture}: the background is the recorded pad with the instruments removed (the median over time). Needle, thread and instruments are drawn over it, and the picture of the pad is shifted like an elastic body where tissue is pushed or pulled \cite{degoes2017}. (5)~\emph{Two eyes}: the hand-held instruments are replaced by two wristed dVRK arms \cite{kazanzides2014}, and the scene is rendered with two virtual cameras 5\,mm apart. The left and right pictures given to the agent are therefore rendered; they are not recorded stereo pictures, and SL does not supply a second view. Position of the lens, pad and needle and the properties of the tissue vary from scene to scene.

The fit is not exact. A single depth reading of SL can be wrong by about 15\,mm, so typical values over many frames were used, and the pad agrees slightly better with an earlier uncalibrated lens model than with the calibrated one. We have not run the agent in a simulator built without SL, so we cannot say how much SL adds over video alone. The agent is not given the SL recordings.

\paragraph{What is physical and what is a rule.} This decides what a success means. Contact between needle, jaws and tissue is computed by explicit rules, not by a continuum model. A needle is held when it lies between the jaws at a feasible place while they close; it then moves with the jaws, subject to rules for settling, turning and slipping. The needle point dents a lip with a force that rises with the dent; at a threshold drawn per scene the surface gives and the needle can only slide through its hole, with spring and drag forces. These phases follow measurements of needle insertion \cite{okamura2004} and of curved needles in suturing \cite{jackson2012}, but as rules. Their constants were set by hand until the side forces in simulated passes resembled, phase by phase, those that SL had recorded in six complete passes. Pulling the wire far off its hole tears the tissue. There is no bleeding, breathing, tissue variation or wear. The fitted constants are parameters of this simulator and not measurements of living tissue. The thread is not tied and no knot is attempted. The simulator was still being corrected during development, including its contact rules and its right-eye picture; it was fixed before the evaluation.

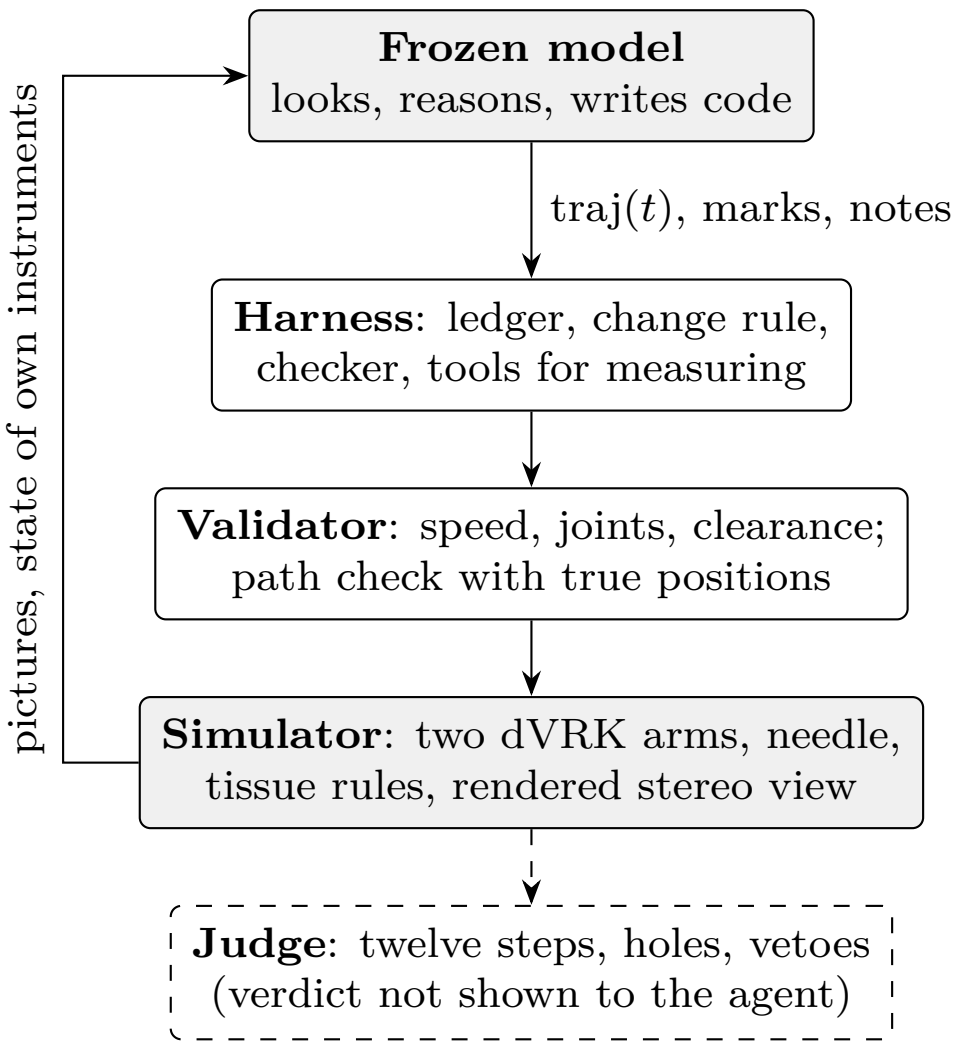
\begin{figure}[t]\centering
\begin{tikzpicture}[font=\footnotesize,>=Stealth,box/.style={draw,rounded corners=2pt,align=center,inner sep=4pt},node distance=5mm and 7mm]
\node[box,fill=black!6] (m) {\textbf{Frozen model}\\looks, reasons, writes code};
\node[box,below=9mm of m] (h) {\textbf{Harness}: ledger, change rule,\\checker, tools for measuring};
\node[box,below=of h] (v) {\textbf{Validator}: speed, joints, clearance;\\path check with true positions};
\node[box,fill=black!6,below=of v] (s) {\textbf{Simulator}: two dVRK arms, needle,\\tissue rules, rendered stereo view};
\node[box,dashed,below=of s] (j) {\textbf{Judge}: twelve steps, holes, vetoes\\(verdict not shown to the agent)};
\draw[->] (m) -- node[right]{$\mathrm{traj}(t)$, marks, notes} (h);\draw[->] (h)--(v);\draw[->] (v)--(s);\draw[->,dashed] (s)--(j);
\draw[->] (s.west) -- ++(-5mm,0) |- node[pos=.25,rotate=90,above]{pictures, state of own instruments} (m.west);
\end{tikzpicture}
\caption{\agent{} in one loop. The model decides from pictures; the program around it checks and executes. Only the path check and the judge read the true state of the scene.}\label{fig:loop}\end{figure}

\subsection{The agent}\label{sec:agent}
Figure~\ref{fig:loop} shows the loop. The model is Claude Opus~5.6 (\texttt{claude-opus-5-6}), called as a hosted service. We do not update its weights; the provider's version behind the name is outside our control. At each decision it receives its instructions, its recent turns, the newest pictures and the measured state of its own instruments, and returns up to three tool calls. Nothing but the instruments is marked in the pictures. The positions of needle, wound and tissue are never given.

\emph{Seeing and measuring.} The agent can look, magnify, and mark the same feature in both eyes, which returns a point in camera coordinates. It can fit the circle of the needle to its own marks.
\emph{Moving.} It writes a function $\mathrm{traj}(t)$ that gives position, orientation and jaw opening of one or both instruments. The server samples it at 100\,Hz and checks speed ($\le 8$\,mm/s and $\le 20^\circ$/s), acceleration, jerk, joint limits and clearance. For piercing and extraction the jaw is carried on the circle of the needle, $p(t)=c+R_n(\theta(t))\,(p_0-c)$, where the centre $c$ and the axis $n$ come from the model's own marks and $\theta(t)$ is a minimum-jerk profile. The agent can preview the motion as ghost jaws and then run it. A refusal names a category only.
\emph{Proving.} After a grasp a tool moves the held needle slightly, and the agent has to show from new marks that the needle moved with the jaws. The test passes when the marks lie within 1.0\,mm and $10^\circ$ of where a held needle would be. Declarations of a finished step need fresh evidence.
\emph{Harness.} The program around the model has four parts besides the tools. A \emph{ledger} lists every closing of the jaws in the episode with pose and measured opening, next to the model's own notes. A \emph{change rule} asks for a written reason after a missed grasp, and for a different approach after three misses in one step. A \emph{checker}, a separate call to the same model that sees only the pictures offered as evidence, says whether the claimed state is visible; it can hold back a claim at most twice per step. Finally the model may use code for calculation alone, without proposing a motion. The ledger holds only values that the model could already read.

\paragraph{Help the agent receives.} The weights are untouched, but the agent is not without prior help. The instructions contain the procedure, geometric rules learned during development, and a worked example in numbers and code templates (jaw poses relative to the needle, rotation angles, phase durations). The example was computed from two needle passes that a programmed expert, not a person, made in the same simulator on two other scenes with access to its true state. The agent sees no pictures or recordings of them. Safety checks use the simulator state to refuse dangerous motions, and gates refuse a step whose evidence is missing. Some checks therefore give the agent indirect information about the scene through the category of a refusal. Table~\ref{tab:info} lists what crosses the boundary. One check uses the true positions of needle and tissue: a planned path of 10\,mm or more is refused if a jaw tip would come within 1\,mm of the tissue or 6\,mm of the needle, except in declared grasp approaches and departures. The agent then reads only ``collision risk''. All other gates are computed from the agent's own marks and the measured pose of its instruments. The judge runs silently; its verdict is not shown to the agent. \ResGuard

\begin{table}[t]\centering\small\caption{What the agent is and is not given.}\label{tab:info}
\begin{tabular}{@{}p{0.47\columnwidth}p{0.47\columnwidth}@{}}\toprule Given & Not given\\\midrule
stereo pictures, camera constants & position of needle, wound, tissue\\
pose, joints and jaw opening of its own instruments & contact, force, holes, holder of the needle\\
needle radius and cross-section & needle pose, marks or masks on the needle\\
numbers from two programmed expert passes on other scenes & the demonstrations or SL recordings themselves\\
picture comparison between the eyes at a place the agent marks & a detector for needle or wound\\
refusal of a path (category only) & reason in numbers; the judge's verdict\\\bottomrule\end{tabular}\end{table}

\input{devfig}
\subsection{Development and freeze}
Instructions, tools and harness were developed on scenes that are not in the evaluation; the full-pass versions were developed on two of them. In diagnosing failures on the two development scenes we used the true state of the simulator; rules learned in this way are in the instructions, their source scenes are not in the evaluation. The limits of the grasp test were also set in this way: the first limits (0.5\,mm and $3^\circ$) rejected needles that were in fact held, and in one run the agent let go of a held needle for this reason. In 102 logged tests, marks on held needles were at most 0.9\,mm from the predicted place, and marks on needles that were not held at least 2.2\,mm, apart from two closings on nothing that the jaw opening already showed. 

What the lessons changed is tested in Section~\ref{sec:dev}. \ResFreeze

\subsection{Evaluation}
Nineteen scenes of the set had never been run by an agent on this task from its start. Twelve were drawn with a fixed random seed, with their order, before any evaluation run; of the other seven, three were used for the comparison of versions below and four stay in reserve. Some of the nineteen had been used by another model in a separate study that began with the needle already loaded; no result of that study was used here. Each scene is run once, with at most 400 decisions and 4\,h. A run without a valid result for technical reasons is repeated once and listed.

The primary outcome is a \emph{clean needle pass}: all twelve steps confirmed by an external judge with access to the simulator state, exactly one entry and one exit hole, and no veto. A veto is raised when, at any time, needle and instrument steel overlap by more than 0.05\,mm, the two instruments overlap, the thread is pulled through an instrument by more than 0.10\,mm, or the needle hangs without support by more than 0.05\,mm; a puncture away from the wound also counts as failure. We report the number of clean passes with the exact (Clopper--Pearson) 95\,\% interval, the number of scenes that reached each step, and all vetoes. With 12 scenes the interval is wide: 12 of 12 would show a rate of at least 74\,\%, and 6 of 12 a rate between 21 and 79\,\%. The evaluation has no comparison group.

\paragraph{Comparison of versions.} To see what the written experience changes when everything else is equal, four versions were run on the same three reserve scenes, once each: f, j and l from development, and w, the frozen version. Simulator, pictures, client program, model and budget were the same; only the instructions, tools and checks of the version differed, for w including the ledger, change rule and checker. The scenes, the versions and the outcomes (clean pass, steps completed, start of the first bite, number of drives) were fixed before the first of these runs; f and w were run first, then j and l. No version had met these scenes.

\section{Results}
\subsection{Development: experience accumulates in writing, not in weights}\label{sec:dev}
The full-pass versions were developed in 19 runs with the evaluated model (Table~\ref{tab:dev}). After each run we looked for the cause of its failure and wrote the lesson into the instructions, a measuring tool or a check. The instructions grew from 4,434 to 9,798 words. Table~\ref{tab:lessons} gives the lessons that mattered most for the motion. The model keeps nothing between runs and does not write these lessons itself.

On the same three scenes, completion rose with the version (Figure~\ref{fig:dev}, Table~\ref{tab:cmp}). Version~f completed all twelve steps on none of the three scenes, version~j on two, and versions~l and~w on all three. All three runs of version~f stopped at step~6. In two of them the needle point was hidden after the handover and no drive began. In the third the needle went through both lips, but it entered 1.2\,mm beyond the permitted stretch of the wound and, by the agent's own marks, $25^\circ$ from square (limit $20^\circ$), so step~7 was not confirmed. The run of version~j that failed tore the tissue while lifting the needle. In all eight completed runs the first drive went through both lips. These drives began 4.3--5.0\,mm from the middle of the wound and 0.3--2.6\,mm below the crest in version~j, and 4.5--5.2\,mm and 1.3--1.9\,mm in versions~l and~w. The completed runs took 240--345 decisions in version~j, 246--298 in~l and 172--224 in~w.

Clean passes did not rise in the same way: there was one, by version~w, and eleven of the twelve runs had a violation. In two scenes this was mostly thread pulled through an instrument by 0.10--0.13\,mm (limit 0.10\,mm). In the third, 991780, every version pricked the pad away from the wound while picking up the needle.

Since only the written experience differed, we attribute the gain in completion to it as a whole and not to any single lesson. The comparison is small: the exact 95\,\% interval is 0--71\,\% for none of three and 29--100\,\% for three of three. Versions~f and~j were written for earlier states of the simulator and were used here as written, which may have put them at a disadvantage. Three runs paused for about half an hour at the usage limit of the model service.

\begin{table*}[t]\centering\small\caption{Lessons from development runs that shaped the trajectories, shortened from the instructions. The version is the first that contained the rule.}\label{tab:lessons}
\begin{tabular}{@{}lp{0.36\textwidth}p{0.53\textwidth}@{}}\toprule Version & What went wrong & Rule written\\\midrule
d & The tip was pushed into the lip and could tear it & Stop 3\,mm above the entry and come down in steps of at most 0.5\,mm; from contact on only rotate about the needle axis\\
f & The needle was let go before enough of it had emerged & Keep turning until at least 8\,mm of needle stand out of the far lip, then release\\
j & One mark ``on the wound'' lands on one lip and shifts the entry by 1--2\,mm & Mark both rims of the slit at two places, take the middle, and enter at the outermost visible edge of the near lip\\
l & A needle held 1--2\,mm deep was squeezed out over the jaw tips & Close only when the needle lies 3\,mm behind the jaw tips\\
l & Jaws closed on the thread read like a real grasp & Before the other hand lets go, mark the steel anew on both sides of the closed jaws\\
n & A start on top of the lip slides over it & Start 1\,mm outside the edge of the lip and 2\,mm deeper than it, then turn\\
q & A depth error of 2\,mm in one mark turns the wound direction by 15--25$^\circ$ & Take the direction from 7--12 marks along one rim, never from two\\
r & Closed jaws that moved away dragged the needle and tore the tissue & If the grasp is in doubt, open in place first, look, and only then back off\\\bottomrule\end{tabular}\end{table*}

\subsection{Evaluation on unseen scenes}
Table~\ref{tab:runs} lists all runs. On the 12 evaluation scenes, \ResMain. \ResStages. \ResCost.

\ResFailLong

\input{evalfig}

\begin{table*}[t]\centering\small\caption{All evaluation runs, in the order drawn beforehand. Steps: number of the twelve steps confirmed by the judge. Violation: any veto or off-site puncture; such a run is not clean.}\label{tab:runs}
\IfFileExists{runs_table.tex}{\input{runs_table}}{\pend{table of all 12 runs}}\end{table*}

\section{Discussion}
\paragraph{What was shown.} A general-purpose model whose weights were never trained for the task carried a curved needle from the pad, through both lips of a wound and out again, on 9 of 12 simulated scenes that were new to it, and did so without any violation on 6. Earlier work with language models in surgical robotics reported results for lifting and handing over a needle \cite{a2405_05226,a2612_23756}; here the same kind of agent continues through contact with tissue to extraction. The tasks and simulators differ, so the rates cannot be compared.

\paragraph{Motion written as mathematics.} Asking the agent to write its trajectories as mathematics worked well. Surgical motion is full of curves, and suturing especially so: a half-circle needle has to enter and leave the tissue along its own arc. A surgeon knows this as turning the wrist so that the needle follows its curve; written as mathematics, it is a rotation about one centre. We therefore consider it important to instruct the agent so that it puts such surgical understanding to use, here where to enter, how square to hold the needle and about which point to turn, and leaves the numbers to its own measurements. The agent does not choose from stored motions. It measures the needle, fits its circle and writes the drive as a rotation about the centre of that circle. In all eleven evaluation runs that reached the drive, and in all eight completed runs of the version comparison, the first drive passed through both lips. Most failures lay elsewhere: in lifting the needle, in finding its point again, and in keeping thread and steel clear of each other. The motion is only as good as the marks it is built on, as the run with a needle plane $25^\circ$ from square shows. We did not test other ways of commanding the robot, so we cannot say how much this form of motion contributes.

\paragraph{Experience outside the weights.} The model forgets everything between runs. What accumulated was text, tools and checks, written by us after each failure. On the same three scenes this raised completion from none to all: the agent did better as experience from the simulator accumulated, while clean passes stayed rare. This suggests that, given a suitable surgical simulator, an agent can learn a surgical task through written experience, without a change of its weights. Here people wrote the lessons; whether the agent can write them itself is open. Clean passes may have stayed rare because the agent can see whether a step is finished, but is not told when the thread is dragged or steel overlaps. Nothing it reads reports such errors, and most of our lessons (Table~\ref{tab:lessons}) concerned reaching the next step. We have not tested this explanation. Written experience can be read, corrected and removed line by line, which may matter where the behaviour of a robot has to be reviewed.

\paragraph{The simulator as the agent's world.} An agent that plans by measuring needs an environment in which the measurements are right. Its marks, the circle it fits and the rules we wrote after each failure are only as good as the geometry and contact of the scene in which they were made. We therefore regard building an accurate simulator as a central part of making such an agent, and not as a preparation for it. In surgery the material for this is mostly video from a monocular endoscope, which shows neither depth and scale nor force. How well such recordings can be turned into a simulated scene (real-to-sim) will largely decide what an agent can practise on. In our solution SurgiLogger had the key role. Mounted on ordinary hand-held instruments and on the laparoscope, it gave the slope and insertion depth that turned the instruments into rulers for the single picture, the viewing direction of the lens, and the side forces to which the contact rules were set. The force measurement was useful above all for deformation. Video shows that a lip yields, but not under what load; the recorded forces gave the rules for how the tissue dents, gives way and drags a reference in human suturing. The match is still rough (Section~\ref{sec:lim}). Endoscope video recorded together with such a sensor is thus a practical way from human surgery to an environment for an agent. 

An unsuitable simulator also misleads the agent. In development versions up to j, the right-eye picture showed the wound lips 1.5 to 3\,mm too near. Measuring in this picture gave the agent wrong depths, and in one run three drives passed above the lip. Such failures cannot be counted against the agent, and rules written from them would teach it the wrong lesson. How much the sensor adds over video alone has still to be measured. In a first check, the recorded commands of one complete run gave the same motion and score when replayed without the force calibration; a replay cannot show whether the agent would have acted differently.

\paragraph{What is missing before a physical robot.} The remaining failures suggest three additions: a warning or a planned path for the thread, a rule for bringing a hidden needle point back into view, for example by moving the endoscope, and a check of the distance between needle point and tissue while the needle is lifted. The agent is also still slow. In the evaluation a run took a median of 1.9\,h (range 1.3--4.0\,h) of real time for 252.5\,s of simulated time, with a median of 242.5 decisions at about half a minute each, and the scene waited while the agent was thinking. Force is not given to the agent at all. The transfer to a physical dVRK, with real stereo pictures and real contact, is our next step.

\subsection{Limitations}\label{sec:lim}
(1) We have not yet carried out the transfer from simulation to a real robot (sim-to-real). All results are from one simulator whose contact is rule-based; it can be easier or harder than a real pad, and success here does not predict success on a robot. We will test the agent on a physical robot with a suture phantom in future work. (2) The scenes come from the same generator as the development scenes: the scenes are new, the kind of scene is not. (3) One closed model was tested once per scene; the provider can change it. (4) The instructions carry a worked example from a programmed expert in the same simulator, and rules from development; we did not test the agent without them. (5) The agent thinks for seconds to minutes per decision while the scene waits; living tissue does not wait. (6) No force is given to the agent, and tissue load is not part of the primary outcome. The simulated force is also not validated: in one development episode the side force on the driving instrument during piercing had a median of 0.36\,N, against 0.91\,N in 17 human takes outside the calibration split. (All 70 takes were used somewhere in building the simulator, so this is not a fully independent test.) (7) The needle pass is one part of suturing; thread management and knots are not covered. (8) The stereo pictures are rendered and free of the blur, glare, smoke and calibration error of a real stereo endoscope; a monocular endoscope would not provide this input. (9) The authors built the agent, the simulator and the judge.

\section{Conclusion}
\Conclusion

\section*{Statements}
Scoring is by a fixed program and not by a model. \AuthorCheck{} Data and code: \DataCode{} Competing interests: Y.S., D.Y., S.J. and H.C. are affiliated with Rosota Inc.
Supplementary video: the development run of Figure~\ref{fig:pass} with the steps named on the screen; playback speed is shown on the screen and the thinking time is cut.
\renewcommand{\bibfont}{\small}\setlength{\bibsep}{2pt plus 1pt}\bibliographystyle{unsrtnat}\bibliography{refs}
\newpage\appendix
\section{Development runs and comparison runs}
\begin{table}[h]\centering\scriptsize\setlength\tabcolsep{3.5pt}\caption{Full-pass development runs of the evaluated model, in order of time. Tools, instructions and simulator changed between versions, so the rows are a history and not a comparison. Runs h and j were stopped by us before their budget was used; in run i the model called one tool outside its set, which had no effect on the scene. Three further runs broke off or were stopped without a usable result, and ten runs were made with a second general-purpose model (none clean).}\label{tab:dev}
\input{devruns}\end{table}
\begin{table}[h]\centering\scriptsize\setlength\tabcolsep{3pt}\caption{All twelve runs of the comparison. Violation: any veto or puncture away from the wound; such a run is not clean.}\label{tab:cmp}
\input{cmp_table}\end{table}
\end{document}

%% file: results.tex
\newcommand{\ResMain}{the agent completed a clean needle pass on 6 of 12 (50\,\%; exact 95\,\% interval 21--79\,\%)}
\newcommand{\ResStages}{All twelve steps, clean or not, were completed on 9 of 12 scenes (exact 95\,\% interval 43--95\,\%). The number of scenes that completed at least the given number of steps was: step 1: 12; step 2: 12; step 3: 12; step 4: 12; step 5: 12; step 6: 12; step 7: 10; step 8: 10; step 9: 9; step 10: 9; step 11: 9; step 12: 9. A violation occurred in 4 runs (thread: 3, unsupported needle: 1, off-site puncture: 1, needle--steel: 1; a run can have more than one)}
\newcommand{\ResCost}{The median number of decisions was 242.5 (range 167--400), the median length 252.5 (range 186--428)\,s of simulated time and 1.9 (range 1.3--4.0)\,h of real time without pauses. Five runs paused for 0.5--2.5\,h at the usage limit of the model service, while the scene stood still; three of them lost one decision to it}
\newcommand{\ResGuard}{In the 12 evaluation runs the number of paths refused by this check was 8; the number of runs with such a refusal was 4.}
\newcommand{\ResFreeze}{Model name, instructions, tools, harness, simulator, scoring and scene order were frozen on 2026-12-26 15:03 (Korean time) as a list of 172 files with checksums (MD5 of the list: \texttt{663afd533f011e1b}); every run checks the list before it starts.}

\newcommand{\PassCaption}{This is a \emph{development} scene (990072, version~u), shown to explain the task; it is not an evaluation result.}

%% file: results_text.tex
\newcommand{\ResFail}{in three of twelve runs all steps were completed but a safety limit was exceeded, and in three the pass was not completed}
\newcommand{\ResFailLong}{Six runs were not clean. Three of them completed all twelve steps but exceeded a safety limit. In 991450 and 992277 the thread was pulled through an instrument by 0.106 and 0.140\,mm (limit 0.10\,mm). In 990823 the needle and the steel of an instrument overlapped by 0.148\,mm (limit 0.05\,mm).

Three runs did not complete the pass. In 992226 the needle point pricked the pad away from the wound while the needle was being lifted. The later drive went through both lips, but the agent misread the emerged point as free steel, turned the needle back and then had too little rotation left to finish the bite. While it withdrew the needle, the tissue tore and the run was stopped automatically. We counted this result and did not repeat the run. In 992127 the needle point left the view of both eyes after the handover. The agent did not find it again, made no bite and used all 400 decisions. In 993069 the needle went through both lips and was pulled out without a violation, but the judge did not confirm step~7: the plane of the needle stood $25^\circ$ from square to the wound, and the limit is $20^\circ$. Steps are confirmed in order, so the later ones did not count. In the other ten runs that reached the drive this angle was $1$--$14^\circ$. The agent itself had declared the pass complete.

All eleven runs that reached the drive passed the needle point through both lips at the first drive (Figure~\ref{fig:evalpaths}).}
\newcommand{\Conclusion}{Without any weight being trained for the task, a general-purpose model that wrote its own trajectories completed a clean needle pass on 6 of 12 unseen simulated scenes, and all twelve steps, clean or not, on 9 of 12. With 12 scenes the uncertainty is wide (21--79\,\% for clean passes). On three further scenes, the lessons written down during development raised completion from none of three with an early version to three of three with the last two, without a change of the weights; they did not make clean passes frequent. The runs that failed after a completed pass exceeded limits on the thread or on contact between needle and steel, which the agent is not told; the others lost sight of the needle, misread its emerged point or held it at too large an angle to the wound. The result shows that such an agent can carry out this part of suturing in simulation, but not yet reliably. It does not show performance on a physical robot.}

%% file: authorinfo.tex
\newcommand{\AuthorList}{Yechan Seo$^{1,2,3}$, Dongho Yee$^{1,2,4,5}$, Seong Jeong$^{1,2,3}$, Hyuk Choi$^{1,2,3}$,\\ Kyu Eun Lee$^{*,6,7}$, Hyoun-Joong Kong$^{*,1,3,8}$\\[3pt]
{\footnotesize\begin{minipage}{0.92\textwidth}\centering $^1$Department of Transdisciplinary Medicine, Seoul National University Hospital. $^2$Rosota Inc., Seoul, Republic of Korea. $^3$Department of Medicine, Seoul National University College of Medicine. $^4$Department of Mechanical Engineering and $^5$Department of Computer Science and Engineering, Seoul National University. $^6$Department of Surgery, Seoul National University Hospital. $^7$Department of Surgery, Seoul National University College of Medicine. $^8$Institute of Convergence Medicine with Innovative Technology, Seoul National University Hospital. $^*$Corresponding authors: Kyu Eun Lee (kyueunlee@snu.ac.kr), Hyoun-Joong Kong (gongcop7@snu.ac.kr).\end{minipage}}}
\newcommand{\PaperDate}{28 December 2026}
\newcommand{\OperatorInfo}{Three people performed the recordings; most were made by medical students.}
\newcommand{\DataCode}{available on reasonable request (yechan.seo@rosota.run).}
\newcommand{\AuthorCheck}{Ethics approval was not sought, because the recordings were made on a silicone phantom and no patients or animals were involved.}

%% file: devfig.tex
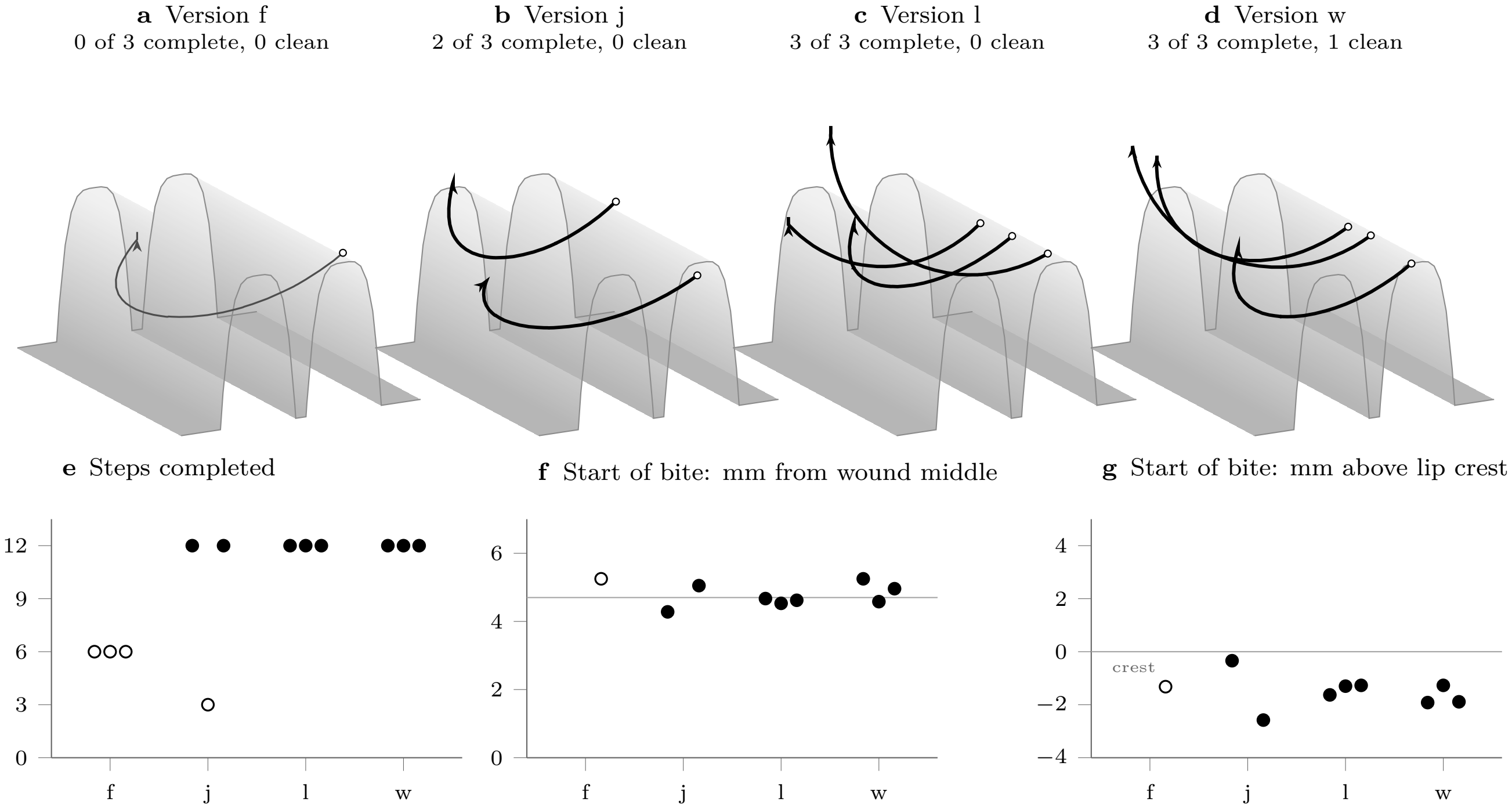
\begin{figure*}[t]\centering
\begin{tikzpicture}\begin{axis}[width=0.40\textwidth,height=6.6cm,colormap={lip}{gray=(0.62) gray=(0.93)},view={62}{18},xmin=0,xmax=12,ymin=-10,ymax=8,zmin=-9.5,zmax=8,axis lines=none,clip=false,title={\textbf{a}\enspace Version f\\[-1pt]{\scriptsize 0 of 3 complete, 0 clean}},title style={font=\footnotesize,align=center,at={(0.5,0.86)},anchor=south}]
\addplot3[surf,shader=interp,opacity=.75,mesh/rows=2] table {
0 -7.0 -8.50
0 -6.65 -8.50
0 -6.3 -8.50
0 -5.95 -8.50
0 -5.6 -8.50
0 -5.25 -8.50
0 -4.9 -8.50
0 -4.7 -8.50
0 -4.55 -6.41
0 -4.2 -3.03
0 -3.85 -1.21
0 -3.5 -0.36
0 -3.15 -0.06
0 -2.8 -0.00
0 -2.5 -0.00
0 -2.45 -0.00
0 -2.1 -0.01
0 -1.75 -0.11
0 -1.4 -0.53
0 -1.05 -1.60
0 -0.7 -3.81
0 -0.35 -7.75
0 -0.3 -8.50
0 0.0 -8.50
0 0.3 -8.50
0 0.35 -7.75
0 0.7 -3.81
0 1.05 -1.60
0 1.4 -0.53
0 1.75 -0.11
0 2.1 -0.01
0 2.45 -0.00
0 2.5 -0.00
0 2.8 -0.00
0 3.15 -0.06
0 3.5 -0.36
0 3.85 -1.21
0 4.2 -3.03
0 4.55 -6.41
0 4.7 -8.50
0 4.9 -8.50
0 5.25 -8.50
0 5.6 -8.50
0 5.95 -8.50
0 6.3 -8.50
0 6.65 -8.50
0 7.0 -8.50

12 -7.0 -8.50
12 -6.65 -8.50
12 -6.3 -8.50
12 -5.95 -8.50
12 -5.6 -8.50
12 -5.25 -8.50
12 -4.9 -8.50
12 -4.7 -8.50
12 -4.55 -6.41
12 -4.2 -3.03
12 -3.85 -1.21
12 -3.5 -0.36
12 -3.15 -0.06
12 -2.8 -0.00
12 -2.5 -0.00
12 -2.45 -0.00
12 -2.1 -0.01
12 -1.75 -0.11
12 -1.4 -0.53
12 -1.05 -1.60
12 -0.7 -3.81
12 -0.35 -7.75
12 -0.3 -8.50
12 0.0 -8.50
12 0.3 -8.50
12 0.35 -7.75
12 0.7 -3.81
12 1.05 -1.60
12 1.4 -0.53
12 1.75 -0.11
12 2.1 -0.01
12 2.45 -0.00
12 2.5 -0.00
12 2.8 -0.00
12 3.15 -0.06
12 3.5 -0.36
12 3.85 -1.21
12 4.2 -3.03
12 4.55 -6.41
12 4.7 -8.50
12 4.9 -8.50
12 5.25 -8.50
12 5.6 -8.50
12 5.95 -8.50
12 6.3 -8.50
12 6.65 -8.50
12 7.0 -8.50
};
\addplot3[black!45,line width=.4pt] coordinates {(0,-7.0,-8.50) (0,-6.65,-8.50) (0,-6.3,-8.50) (0,-5.95,-8.50) (0,-5.6,-8.50) (0,-5.25,-8.50) (0,-4.9,-8.50) (0,-4.7,-8.50) (0,-4.55,-6.41) (0,-4.2,-3.03) (0,-3.85,-1.21) (0,-3.5,-0.36) (0,-3.15,-0.06) (0,-2.8,-0.00) (0,-2.5,-0.00) (0,-2.45,-0.00) (0,-2.1,-0.01) (0,-1.75,-0.11) (0,-1.4,-0.53) (0,-1.05,-1.60) (0,-0.7,-3.81) (0,-0.35,-7.75) (0,-0.3,-8.50) (0,0.0,-8.50) (0,0.3,-8.50) (0,0.35,-7.75) (0,0.7,-3.81) (0,1.05,-1.60) (0,1.4,-0.53) (0,1.75,-0.11) (0,2.1,-0.01) (0,2.45,-0.00) (0,2.5,-0.00) (0,2.8,-0.00) (0,3.15,-0.06) (0,3.5,-0.36) (0,3.85,-1.21) (0,4.2,-3.03) (0,4.55,-6.41) (0,4.7,-8.50) (0,4.9,-8.50) (0,5.25,-8.50) (0,5.6,-8.50) (0,5.95,-8.50) (0,6.3,-8.50) (0,6.65,-8.50) (0,7.0,-8.50)};
\addplot3[black!45,line width=.4pt] coordinates {(12,-7.0,-8.50) (12,-6.65,-8.50) (12,-6.3,-8.50) (12,-5.95,-8.50) (12,-5.6,-8.50) (12,-5.25,-8.50) (12,-4.9,-8.50) (12,-4.7,-8.50) (12,-4.55,-6.41) (12,-4.2,-3.03) (12,-3.85,-1.21) (12,-3.5,-0.36) (12,-3.15,-0.06) (12,-2.8,-0.00) (12,-2.5,-0.00) (12,-2.45,-0.00) (12,-2.1,-0.01) (12,-1.75,-0.11) (12,-1.4,-0.53) (12,-1.05,-1.60) (12,-0.7,-3.81) (12,-0.35,-7.75) (12,-0.3,-8.50) (12,0.0,-8.50) (12,0.3,-8.50) (12,0.35,-7.75) (12,0.7,-3.81) (12,1.05,-1.60) (12,1.4,-0.53) (12,1.75,-0.11) (12,2.1,-0.01) (12,2.45,-0.00) (12,2.5,-0.00) (12,2.8,-0.00) (12,3.15,-0.06) (12,3.5,-0.36) (12,3.85,-1.21) (12,4.2,-3.03) (12,4.55,-6.41) (12,4.7,-8.50) (12,4.9,-8.50) (12,5.25,-8.50) (12,5.6,-8.50) (12,5.95,-8.50) (12,6.3,-8.50) (12,6.65,-8.50) (12,7.0,-8.50)};
\addplot3[black!70,line width=.6pt,-{Stealth[length=4pt]}] coordinates {(8.50,5.25,-1.32) (8.47,5.18,-1.40) (8.33,4.84,-1.78) (8.10,4.21,-2.35) (7.90,3.55,-2.85) (7.80,3.15,-3.11) (7.78,3.08,-3.15) (7.76,2.96,-3.22) (7.64,2.45,-3.48) (7.49,1.64,-3.83) (7.37,0.85,-4.08) (7.32,0.42,-4.18) (7.32,0.36,-4.20) (7.31,0.28,-4.22) (7.28,-0.08,-4.28) (7.23,-0.75,-4.37) (7.21,-1.64,-4.40) (7.22,-2.57,-4.35) (7.27,-3.34,-4.23) (7.32,-3.84,-4.12) (7.35,-4.02,-4.07) (7.35,-4.06,-4.08) (7.36,-4.16,-4.06) (7.41,-4.49,-3.95) (7.52,-5.04,-3.75) (7.70,-5.72,-3.44) (7.92,-6.37,-3.08) (8.12,-6.87,-2.74) (8.26,-7.16,-2.52) (8.31,-7.25,-2.45) (8.31,-7.27,-2.44) (8.38,-7.38,-2.34) (8.57,-7.71,-2.04) (8.92,-8.20,-1.53) (9.40,-8.72,-0.85) (9.91,-9.14,-0.13) (10.33,-9.40,0.45) (10.58,-9.53,0.80) (10.65,-9.56,0.90) (10.66,-9.57,0.92) (10.81,-9.62,1.12) (11.15,-9.73,1.59) (11.60,-9.82,2.23) (12.01,-9.85,2.82) (12.26,-9.84,3.18) (12.33,-9.83,3.28) (12.33,-9.83,3.28)};
\addplot3[only marks,mark=*,mark size=1.1pt,fill=white,draw=black] coordinates {(8.50,5.25,-1.32)};\end{axis}\end{tikzpicture}\hspace{-6.5mm}
\begin{tikzpicture}\begin{axis}[width=0.40\textwidth,height=6.6cm,colormap={lip}{gray=(0.62) gray=(0.93)},view={62}{18},xmin=0,xmax=12,ymin=-10,ymax=8,zmin=-9.5,zmax=8,axis lines=none,clip=false,title={\textbf{b}\enspace Version j\\[-1pt]{\scriptsize 2 of 3 complete, 0 clean}},title style={font=\footnotesize,align=center,at={(0.5,0.86)},anchor=south}]
\addplot3[surf,shader=interp,opacity=.75,mesh/rows=2] table {
0 -7.0 -8.50
0 -6.65 -8.50
0 -6.3 -8.50
0 -5.95 -8.50
0 -5.6 -8.50
0 -5.25 -8.50
0 -4.9 -8.50
0 -4.7 -8.50
0 -4.55 -6.41
0 -4.2 -3.03
0 -3.85 -1.21
0 -3.5 -0.36
0 -3.15 -0.06
0 -2.8 -0.00
0 -2.5 -0.00
0 -2.45 -0.00
0 -2.1 -0.01
0 -1.75 -0.11
0 -1.4 -0.53
0 -1.05 -1.60
0 -0.7 -3.81
0 -0.35 -7.75
0 -0.3 -8.50
0 0.0 -8.50
0 0.3 -8.50
0 0.35 -7.75
0 0.7 -3.81
0 1.05 -1.60
0 1.4 -0.53
0 1.75 -0.11
0 2.1 -0.01
0 2.45 -0.00
0 2.5 -0.00
0 2.8 -0.00
0 3.15 -0.06
0 3.5 -0.36
0 3.85 -1.21
0 4.2 -3.03
0 4.55 -6.41
0 4.7 -8.50
0 4.9 -8.50
0 5.25 -8.50
0 5.6 -8.50
0 5.95 -8.50
0 6.3 -8.50
0 6.65 -8.50
0 7.0 -8.50

12 -7.0 -8.50
12 -6.65 -8.50
12 -6.3 -8.50
12 -5.95 -8.50
12 -5.6 -8.50
12 -5.25 -8.50
12 -4.9 -8.50
12 -4.7 -8.50
12 -4.55 -6.41
12 -4.2 -3.03
12 -3.85 -1.21
12 -3.5 -0.36
12 -3.15 -0.06
12 -2.8 -0.00
12 -2.5 -0.00
12 -2.45 -0.00
12 -2.1 -0.01
12 -1.75 -0.11
12 -1.4 -0.53
12 -1.05 -1.60
12 -0.7 -3.81
12 -0.35 -7.75
12 -0.3 -8.50
12 0.0 -8.50
12 0.3 -8.50
12 0.35 -7.75
12 0.7 -3.81
12 1.05 -1.60
12 1.4 -0.53
12 1.75 -0.11
12 2.1 -0.01
12 2.45 -0.00
12 2.5 -0.00
12 2.8 -0.00
12 3.15 -0.06
12 3.5 -0.36
12 3.85 -1.21
12 4.2 -3.03
12 4.55 -6.41
12 4.7 -8.50
12 4.9 -8.50
12 5.25 -8.50
12 5.6 -8.50
12 5.95 -8.50
12 6.3 -8.50
12 6.65 -8.50
12 7.0 -8.50
};
\addplot3[black!45,line width=.4pt] coordinates {(0,-7.0,-8.50) (0,-6.65,-8.50) (0,-6.3,-8.50) (0,-5.95,-8.50) (0,-5.6,-8.50) (0,-5.25,-8.50) (0,-4.9,-8.50) (0,-4.7,-8.50) (0,-4.55,-6.41) (0,-4.2,-3.03) (0,-3.85,-1.21) (0,-3.5,-0.36) (0,-3.15,-0.06) (0,-2.8,-0.00) (0,-2.5,-0.00) (0,-2.45,-0.00) (0,-2.1,-0.01) (0,-1.75,-0.11) (0,-1.4,-0.53) (0,-1.05,-1.60) (0,-0.7,-3.81) (0,-0.35,-7.75) (0,-0.3,-8.50) (0,0.0,-8.50) (0,0.3,-8.50) (0,0.35,-7.75) (0,0.7,-3.81) (0,1.05,-1.60) (0,1.4,-0.53) (0,1.75,-0.11) (0,2.1,-0.01) (0,2.45,-0.00) (0,2.5,-0.00) (0,2.8,-0.00) (0,3.15,-0.06) (0,3.5,-0.36) (0,3.85,-1.21) (0,4.2,-3.03) (0,4.55,-6.41) (0,4.7,-8.50) (0,4.9,-8.50) (0,5.25,-8.50) (0,5.6,-8.50) (0,5.95,-8.50) (0,6.3,-8.50) (0,6.65,-8.50) (0,7.0,-8.50)};
\addplot3[black!45,line width=.4pt] coordinates {(12,-7.0,-8.50) (12,-6.65,-8.50) (12,-6.3,-8.50) (12,-5.95,-8.50) (12,-5.6,-8.50) (12,-5.25,-8.50) (12,-4.9,-8.50) (12,-4.7,-8.50) (12,-4.55,-6.41) (12,-4.2,-3.03) (12,-3.85,-1.21) (12,-3.5,-0.36) (12,-3.15,-0.06) (12,-2.8,-0.00) (12,-2.5,-0.00) (12,-2.45,-0.00) (12,-2.1,-0.01) (12,-1.75,-0.11) (12,-1.4,-0.53) (12,-1.05,-1.60) (12,-0.7,-3.81) (12,-0.35,-7.75) (12,-0.3,-8.50) (12,0.0,-8.50) (12,0.3,-8.50) (12,0.35,-7.75) (12,0.7,-3.81) (12,1.05,-1.60) (12,1.4,-0.53) (12,1.75,-0.11) (12,2.1,-0.01) (12,2.45,-0.00) (12,2.5,-0.00) (12,2.8,-0.00) (12,3.15,-0.06) (12,3.5,-0.36) (12,3.85,-1.21) (12,4.2,-3.03) (12,4.55,-6.41) (12,4.7,-8.50) (12,4.9,-8.50) (12,5.25,-8.50) (12,5.6,-8.50) (12,5.95,-8.50) (12,6.3,-8.50) (12,6.65,-8.50) (12,7.0,-8.50)};
\addplot3[black,line width=1.1pt,-{Stealth[length=4pt]}] coordinates {(3.50,4.28,-0.34) (3.50,4.25,-0.36) (3.49,4.11,-0.47) (3.49,3.80,-0.71) (3.49,3.31,-1.04) (3.50,2.69,-1.39) (3.53,2.03,-1.69) (3.57,1.43,-1.92) (3.60,0.99,-2.05) (3.63,0.74,-2.11) (3.63,0.67,-2.13) (3.64,0.66,-2.13) (3.65,0.57,-2.15) (3.68,0.29,-2.21) (3.74,-0.17,-2.28) (3.83,-0.79,-2.33) (3.95,-1.50,-2.33) (4.09,-2.19,-2.28) (4.23,-2.79,-2.18) (4.34,-3.23,-2.08) (4.41,-3.48,-2.02) (4.44,-3.56,-1.99) (4.44,-3.58,-1.99) (4.46,-3.64,-1.97) (4.52,-3.86,-1.90) (4.65,-4.25,-1.75) (4.84,-4.77,-1.51) (5.07,-5.36,-1.19) (5.33,-5.93,-0.80) (5.58,-6.41,-0.41) (5.78,-6.76,-0.08) (5.91,-6.96,0.13) (5.96,-7.04,0.22) (5.96,-7.05,0.23) (5.98,-7.07,0.25) (6.04,-7.17,0.37) (6.17,-7.36,0.60) (6.38,-7.63,0.98) (6.65,-7.94,1.49) (6.96,-8.24,2.09) (7.27,-8.49,2.74) (7.55,-8.67,3.37) (7.78,-8.78,3.91) (7.93,-8.84,4.30) (8.02,-8.86,4.54) (8.06,-8.87,4.62) (8.06,-8.87,4.63)};
\addplot3[only marks,mark=*,mark size=1.1pt,fill=white,draw=black] coordinates {(3.50,4.28,-0.34)};
\addplot3[black,line width=1.1pt,-{Stealth[length=4pt]}] coordinates {(8.50,5.05,-2.58) (8.49,5.03,-2.60) (8.45,4.91,-2.71) (8.35,4.64,-2.95) (8.21,4.21,-3.28) (8.05,3.65,-3.66) (7.90,3.04,-4.00) (7.78,2.46,-4.27) (7.69,2.00,-4.45) (7.65,1.72,-4.55) (7.63,1.62,-4.58) (7.63,1.61,-4.59) (7.62,1.56,-4.60) (7.59,1.36,-4.66) (7.54,1.00,-4.75) (7.48,0.46,-4.86) (7.43,-0.20,-4.96) (7.40,-0.90,-5.00) (7.39,-1.57,-4.99) (7.40,-2.12,-4.95) (7.42,-2.50,-4.91) (7.43,-2.70,-4.88) (7.44,-2.76,-4.87) (7.44,-2.77,-4.87) (7.44,-2.86,-4.85) (7.47,-3.10,-4.80) (7.51,-3.52,-4.70) (7.60,-4.08,-4.54) (7.73,-4.72,-4.30) (7.90,-5.34,-4.01) (8.08,-5.89,-3.71) (8.25,-6.30,-3.44) (8.37,-6.56,-3.25) (8.43,-6.68,-3.16) (8.44,-6.71,-3.15) (8.44,-6.73,-3.14) (8.49,-6.83,-3.06) (8.61,-7.04,-2.88) (8.82,-7.38,-2.57) (9.12,-7.78,-2.14) (9.48,-8.18,-1.64) (9.86,-8.52,-1.10) (10.22,-8.79,-0.61) (10.50,-8.95,-0.23) (10.68,-9.05,0.01) (10.75,-9.08,0.11) (10.76,-9.08,0.12)};
\addplot3[only marks,mark=*,mark size=1.1pt,fill=white,draw=black] coordinates {(8.50,5.05,-2.58)};\end{axis}\end{tikzpicture}\hspace{-6.5mm}
\begin{tikzpicture}\begin{axis}[width=0.40\textwidth,height=6.6cm,colormap={lip}{gray=(0.62) gray=(0.93)},view={62}{18},xmin=0,xmax=12,ymin=-10,ymax=8,zmin=-9.5,zmax=8,axis lines=none,clip=false,title={\textbf{c}\enspace Version l\\[-1pt]{\scriptsize 3 of 3 complete, 0 clean}},title style={font=\footnotesize,align=center,at={(0.5,0.86)},anchor=south}]
\addplot3[surf,shader=interp,opacity=.75,mesh/rows=2] table {
0 -7.0 -8.50
0 -6.65 -8.50
0 -6.3 -8.50
0 -5.95 -8.50
0 -5.6 -8.50
0 -5.25 -8.50
0 -4.9 -8.50
0 -4.7 -8.50
0 -4.55 -6.41
0 -4.2 -3.03
0 -3.85 -1.21
0 -3.5 -0.36
0 -3.15 -0.06
0 -2.8 -0.00
0 -2.5 -0.00
0 -2.45 -0.00
0 -2.1 -0.01
0 -1.75 -0.11
0 -1.4 -0.53
0 -1.05 -1.60
0 -0.7 -3.81
0 -0.35 -7.75
0 -0.3 -8.50
0 0.0 -8.50
0 0.3 -8.50
0 0.35 -7.75
0 0.7 -3.81
0 1.05 -1.60
0 1.4 -0.53
0 1.75 -0.11
0 2.1 -0.01
0 2.45 -0.00
0 2.5 -0.00
0 2.8 -0.00
0 3.15 -0.06
0 3.5 -0.36
0 3.85 -1.21
0 4.2 -3.03
0 4.55 -6.41
0 4.7 -8.50
0 4.9 -8.50
0 5.25 -8.50
0 5.6 -8.50
0 5.95 -8.50
0 6.3 -8.50
0 6.65 -8.50
0 7.0 -8.50

12 -7.0 -8.50
12 -6.65 -8.50
12 -6.3 -8.50
12 -5.95 -8.50
12 -5.6 -8.50
12 -5.25 -8.50
12 -4.9 -8.50
12 -4.7 -8.50
12 -4.55 -6.41
12 -4.2 -3.03
12 -3.85 -1.21
12 -3.5 -0.36
12 -3.15 -0.06
12 -2.8 -0.00
12 -2.5 -0.00
12 -2.45 -0.00
12 -2.1 -0.01
12 -1.75 -0.11
12 -1.4 -0.53
12 -1.05 -1.60
12 -0.7 -3.81
12 -0.35 -7.75
12 -0.3 -8.50
12 0.0 -8.50
12 0.3 -8.50
12 0.35 -7.75
12 0.7 -3.81
12 1.05 -1.60
12 1.4 -0.53
12 1.75 -0.11
12 2.1 -0.01
12 2.45 -0.00
12 2.5 -0.00
12 2.8 -0.00
12 3.15 -0.06
12 3.5 -0.36
12 3.85 -1.21
12 4.2 -3.03
12 4.55 -6.41
12 4.7 -8.50
12 4.9 -8.50
12 5.25 -8.50
12 5.6 -8.50
12 5.95 -8.50
12 6.3 -8.50
12 6.65 -8.50
12 7.0 -8.50
};
\addplot3[black!45,line width=.4pt] coordinates {(0,-7.0,-8.50) (0,-6.65,-8.50) (0,-6.3,-8.50) (0,-5.95,-8.50) (0,-5.6,-8.50) (0,-5.25,-8.50) (0,-4.9,-8.50) (0,-4.7,-8.50) (0,-4.55,-6.41) (0,-4.2,-3.03) (0,-3.85,-1.21) (0,-3.5,-0.36) (0,-3.15,-0.06) (0,-2.8,-0.00) (0,-2.5,-0.00) (0,-2.45,-0.00) (0,-2.1,-0.01) (0,-1.75,-0.11) (0,-1.4,-0.53) (0,-1.05,-1.60) (0,-0.7,-3.81) (0,-0.35,-7.75) (0,-0.3,-8.50) (0,0.0,-8.50) (0,0.3,-8.50) (0,0.35,-7.75) (0,0.7,-3.81) (0,1.05,-1.60) (0,1.4,-0.53) (0,1.75,-0.11) (0,2.1,-0.01) (0,2.45,-0.00) (0,2.5,-0.00) (0,2.8,-0.00) (0,3.15,-0.06) (0,3.5,-0.36) (0,3.85,-1.21) (0,4.2,-3.03) (0,4.55,-6.41) (0,4.7,-8.50) (0,4.9,-8.50) (0,5.25,-8.50) (0,5.6,-8.50) (0,5.95,-8.50) (0,6.3,-8.50) (0,6.65,-8.50) (0,7.0,-8.50)};
\addplot3[black!45,line width=.4pt] coordinates {(12,-7.0,-8.50) (12,-6.65,-8.50) (12,-6.3,-8.50) (12,-5.95,-8.50) (12,-5.6,-8.50) (12,-5.25,-8.50) (12,-4.9,-8.50) (12,-4.7,-8.50) (12,-4.55,-6.41) (12,-4.2,-3.03) (12,-3.85,-1.21) (12,-3.5,-0.36) (12,-3.15,-0.06) (12,-2.8,-0.00) (12,-2.5,-0.00) (12,-2.45,-0.00) (12,-2.1,-0.01) (12,-1.75,-0.11) (12,-1.4,-0.53) (12,-1.05,-1.60) (12,-0.7,-3.81) (12,-0.35,-7.75) (12,-0.3,-8.50) (12,0.0,-8.50) (12,0.3,-8.50) (12,0.35,-7.75) (12,0.7,-3.81) (12,1.05,-1.60) (12,1.4,-0.53) (12,1.75,-0.11) (12,2.1,-0.01) (12,2.45,-0.00) (12,2.5,-0.00) (12,2.8,-0.00) (12,3.15,-0.06) (12,3.5,-0.36) (12,3.85,-1.21) (12,4.2,-3.03) (12,4.55,-6.41) (12,4.7,-8.50) (12,4.9,-8.50) (12,5.25,-8.50) (12,5.6,-8.50) (12,5.95,-8.50) (12,6.3,-8.50) (12,6.65,-8.50) (12,7.0,-8.50)};
\addplot3[black,line width=1.1pt,-{Stealth[length=4pt]}] coordinates {(3.50,4.67,-1.63) (3.50,4.66,-1.64) (3.51,4.59,-1.69) (3.52,4.45,-1.78) (3.54,4.21,-1.94) (3.58,3.87,-2.14) (3.61,3.45,-2.35) (3.65,2.98,-2.56) (3.68,2.49,-2.74) (3.71,2.03,-2.88) (3.74,1.62,-2.98) (3.76,1.31,-3.04) (3.77,1.11,-3.07) (3.77,1.01,-3.09) (3.77,0.98,-3.09) (3.77,0.98,-3.09) (3.78,0.93,-3.10) (3.78,0.81,-3.11) (3.79,0.59,-3.13) (3.81,0.26,-3.15) (3.82,-0.15,-3.16) (3.84,-0.63,-3.15) (3.85,-1.14,-3.10) (3.86,-1.65,-3.02) (3.86,-2.12,-2.91) (3.86,-2.53,-2.80) (3.86,-2.84,-2.70) (3.86,-3.06,-2.62) (3.86,-3.19,-2.57) (3.86,-3.23,-2.55) (3.86,-3.24,-2.55) (3.86,-3.25,-2.54) (3.86,-3.33,-2.51) (3.85,-3.49,-2.44) (3.85,-3.74,-2.33) (3.84,-4.06,-2.16) (3.82,-4.45,-1.93) (3.80,-4.87,-1.66) (3.76,-5.29,-1.35) (3.73,-5.67,-1.02) (3.69,-6.00,-0.71) (3.66,-6.26,-0.43) (3.63,-6.44,-0.22) (3.61,-6.56,-0.08) (3.60,-6.61,-0.01) (3.60,-6.63,0.01) (3.60,-6.63,0.01)};
\addplot3[only marks,mark=*,mark size=1.1pt,fill=white,draw=black] coordinates {(3.50,4.67,-1.63)};
\addplot3[black,line width=1.1pt,-{Stealth[length=4pt]}] coordinates {(6.00,4.53,-1.30) (6.00,4.51,-1.32) (5.99,4.38,-1.42) (5.97,4.09,-1.62) (5.95,3.64,-1.91) (5.93,3.06,-2.22) (5.93,2.43,-2.51) (5.95,1.83,-2.72) (5.98,1.36,-2.85) (6.00,1.07,-2.92) (6.00,0.95,-2.94) (6.01,0.94,-2.95) (6.01,0.90,-2.95) (6.02,0.72,-2.99) (6.06,0.36,-3.04) (6.12,-0.17,-3.09) (6.21,-0.80,-3.11) (6.32,-1.48,-3.08) (6.45,-2.11,-2.99) (6.58,-2.63,-2.89) (6.67,-2.98,-2.79) (6.73,-3.16,-2.74) (6.74,-3.21,-2.72) (6.74,-3.22,-2.72) (6.77,-3.31,-2.69) (6.84,-3.54,-2.61) (6.97,-3.92,-2.46) (7.16,-4.42,-2.22) (7.39,-4.97,-1.89) (7.65,-5.50,-1.52) (7.90,-5.95,-1.15) (8.11,-6.27,-0.83) (8.24,-6.47,-0.62) (8.30,-6.55,-0.52) (8.31,-6.57,-0.51) (8.33,-6.58,-0.49) (8.39,-6.67,-0.38) (8.54,-6.85,-0.15) (8.76,-7.11,0.23) (9.06,-7.40,0.73) (9.38,-7.67,1.31) (9.70,-7.88,1.89) (9.97,-8.02,2.41) (10.16,-8.10,2.80) (10.27,-8.14,3.02) (10.31,-8.15,3.10) (10.31,-8.15,3.11)};
\addplot3[only marks,mark=*,mark size=1.1pt,fill=white,draw=black] coordinates {(6.00,4.53,-1.30)};
\addplot3[black,line width=1.1pt,-{Stealth[length=4pt]}] coordinates {(8.50,4.62,-1.27) (8.50,4.59,-1.29) (8.49,4.44,-1.35) (8.48,4.11,-1.48) (8.46,3.61,-1.66) (8.43,2.97,-1.82) (8.39,2.29,-1.94) (8.35,1.66,-1.99) (8.32,1.17,-2.00) (8.30,0.87,-2.00) (8.29,0.76,-1.99) (8.29,0.74,-1.99) (8.29,0.70,-1.99) (8.27,0.51,-1.97) (8.24,0.15,-1.93) (8.20,-0.37,-1.84) (8.14,-0.99,-1.69) (8.07,-1.64,-1.47) (8.01,-2.23,-1.22) (7.95,-2.71,-0.97) (7.91,-3.03,-0.78) (7.88,-3.19,-0.68) (7.88,-3.24,-0.65) (7.88,-3.25,-0.64) (7.86,-3.32,-0.59) (7.84,-3.52,-0.45) (7.78,-3.86,-0.19) (7.71,-4.29,0.19) (7.63,-4.76,0.67) (7.54,-5.19,1.19) (7.47,-5.54,1.69) (7.41,-5.79,2.10) (7.37,-5.93,2.37) (7.35,-6.00,2.49) (7.35,-6.01,2.51) (7.34,-6.02,2.53) (7.33,-6.08,2.66) (7.29,-6.21,2.95) (7.23,-6.38,3.41) (7.16,-6.56,4.00) (7.09,-6.71,4.67) (7.03,-6.80,5.32) (6.98,-6.83,5.89) (6.95,-6.83,6.31) (6.93,-6.82,6.55) (6.93,-6.81,6.64) (6.93,-6.81,6.64)};
\addplot3[only marks,mark=*,mark size=1.1pt,fill=white,draw=black] coordinates {(8.50,4.62,-1.27)};\end{axis}\end{tikzpicture}\hspace{-6.5mm}
\begin{tikzpicture}\begin{axis}[width=0.40\textwidth,height=6.6cm,colormap={lip}{gray=(0.62) gray=(0.93)},view={62}{18},xmin=0,xmax=12,ymin=-10,ymax=8,zmin=-9.5,zmax=8,axis lines=none,clip=false,title={\textbf{d}\enspace Version w\\[-1pt]{\scriptsize 3 of 3 complete, 1 clean}},title style={font=\footnotesize,align=center,at={(0.5,0.86)},anchor=south}]
\addplot3[surf,shader=interp,opacity=.75,mesh/rows=2] table {
0 -7.0 -8.50
0 -6.65 -8.50
0 -6.3 -8.50
0 -5.95 -8.50
0 -5.6 -8.50
0 -5.25 -8.50
0 -4.9 -8.50
0 -4.7 -8.50
0 -4.55 -6.41
0 -4.2 -3.03
0 -3.85 -1.21
0 -3.5 -0.36
0 -3.15 -0.06
0 -2.8 -0.00
0 -2.5 -0.00
0 -2.45 -0.00
0 -2.1 -0.01
0 -1.75 -0.11
0 -1.4 -0.53
0 -1.05 -1.60
0 -0.7 -3.81
0 -0.35 -7.75
0 -0.3 -8.50
0 0.0 -8.50
0 0.3 -8.50
0 0.35 -7.75
0 0.7 -3.81
0 1.05 -1.60
0 1.4 -0.53
0 1.75 -0.11
0 2.1 -0.01
0 2.45 -0.00
0 2.5 -0.00
0 2.8 -0.00
0 3.15 -0.06
0 3.5 -0.36
0 3.85 -1.21
0 4.2 -3.03
0 4.55 -6.41
0 4.7 -8.50
0 4.9 -8.50
0 5.25 -8.50
0 5.6 -8.50
0 5.95 -8.50
0 6.3 -8.50
0 6.65 -8.50
0 7.0 -8.50

12 -7.0 -8.50
12 -6.65 -8.50
12 -6.3 -8.50
12 -5.95 -8.50
12 -5.6 -8.50
12 -5.25 -8.50
12 -4.9 -8.50
12 -4.7 -8.50
12 -4.55 -6.41
12 -4.2 -3.03
12 -3.85 -1.21
12 -3.5 -0.36
12 -3.15 -0.06
12 -2.8 -0.00
12 -2.5 -0.00
12 -2.45 -0.00
12 -2.1 -0.01
12 -1.75 -0.11
12 -1.4 -0.53
12 -1.05 -1.60
12 -0.7 -3.81
12 -0.35 -7.75
12 -0.3 -8.50
12 0.0 -8.50
12 0.3 -8.50
12 0.35 -7.75
12 0.7 -3.81
12 1.05 -1.60
12 1.4 -0.53
12 1.75 -0.11
12 2.1 -0.01
12 2.45 -0.00
12 2.5 -0.00
12 2.8 -0.00
12 3.15 -0.06
12 3.5 -0.36
12 3.85 -1.21
12 4.2 -3.03
12 4.55 -6.41
12 4.7 -8.50
12 4.9 -8.50
12 5.25 -8.50
12 5.6 -8.50
12 5.95 -8.50
12 6.3 -8.50
12 6.65 -8.50
12 7.0 -8.50
};
\addplot3[black!45,line width=.4pt] coordinates {(0,-7.0,-8.50) (0,-6.65,-8.50) (0,-6.3,-8.50) (0,-5.95,-8.50) (0,-5.6,-8.50) (0,-5.25,-8.50) (0,-4.9,-8.50) (0,-4.7,-8.50) (0,-4.55,-6.41) (0,-4.2,-3.03) (0,-3.85,-1.21) (0,-3.5,-0.36) (0,-3.15,-0.06) (0,-2.8,-0.00) (0,-2.5,-0.00) (0,-2.45,-0.00) (0,-2.1,-0.01) (0,-1.75,-0.11) (0,-1.4,-0.53) (0,-1.05,-1.60) (0,-0.7,-3.81) (0,-0.35,-7.75) (0,-0.3,-8.50) (0,0.0,-8.50) (0,0.3,-8.50) (0,0.35,-7.75) (0,0.7,-3.81) (0,1.05,-1.60) (0,1.4,-0.53) (0,1.75,-0.11) (0,2.1,-0.01) (0,2.45,-0.00) (0,2.5,-0.00) (0,2.8,-0.00) (0,3.15,-0.06) (0,3.5,-0.36) (0,3.85,-1.21) (0,4.2,-3.03) (0,4.55,-6.41) (0,4.7,-8.50) (0,4.9,-8.50) (0,5.25,-8.50) (0,5.6,-8.50) (0,5.95,-8.50) (0,6.3,-8.50) (0,6.65,-8.50) (0,7.0,-8.50)};
\addplot3[black!45,line width=.4pt] coordinates {(12,-7.0,-8.50) (12,-6.65,-8.50) (12,-6.3,-8.50) (12,-5.95,-8.50) (12,-5.6,-8.50) (12,-5.25,-8.50) (12,-4.9,-8.50) (12,-4.7,-8.50) (12,-4.55,-6.41) (12,-4.2,-3.03) (12,-3.85,-1.21) (12,-3.5,-0.36) (12,-3.15,-0.06) (12,-2.8,-0.00) (12,-2.5,-0.00) (12,-2.45,-0.00) (12,-2.1,-0.01) (12,-1.75,-0.11) (12,-1.4,-0.53) (12,-1.05,-1.60) (12,-0.7,-3.81) (12,-0.35,-7.75) (12,-0.3,-8.50) (12,0.0,-8.50) (12,0.3,-8.50) (12,0.35,-7.75) (12,0.7,-3.81) (12,1.05,-1.60) (12,1.4,-0.53) (12,1.75,-0.11) (12,2.1,-0.01) (12,2.45,-0.00) (12,2.5,-0.00) (12,2.8,-0.00) (12,3.15,-0.06) (12,3.5,-0.36) (12,3.85,-1.21) (12,4.2,-3.03) (12,4.55,-6.41) (12,4.7,-8.50) (12,4.9,-8.50) (12,5.25,-8.50) (12,5.6,-8.50) (12,5.95,-8.50) (12,6.3,-8.50) (12,6.65,-8.50) (12,7.0,-8.50)};
\addplot3[black,line width=1.1pt,-{Stealth[length=4pt]}] coordinates {(3.50,5.25,-1.92) (3.50,5.23,-1.94) (3.50,5.10,-2.01) (3.49,4.83,-2.16) (3.49,4.41,-2.37) (3.49,3.85,-2.59) (3.49,3.23,-2.79) (3.50,2.62,-2.94) (3.51,2.10,-3.03) (3.52,1.73,-3.07) (3.52,1.53,-3.08) (3.52,1.47,-3.09) (3.53,1.46,-3.09) (3.53,1.37,-3.09) (3.54,1.11,-3.10) (3.56,0.67,-3.09) (3.58,0.07,-3.05) (3.62,-0.60,-2.94) (3.67,-1.28,-2.77) (3.72,-1.86,-2.58) (3.76,-2.29,-2.40) (3.78,-2.55,-2.28) (3.79,-2.65,-2.23) (3.79,-2.66,-2.23) (3.80,-2.70,-2.21) (3.82,-2.87,-2.12) (3.86,-3.19,-1.94) (3.91,-3.65,-1.64) (3.99,-4.17,-1.24) (4.08,-4.69,-0.77) (4.17,-5.13,-0.30) (4.24,-5.47,0.11) (4.29,-5.67,0.40) (4.32,-5.77,0.55) (4.32,-5.79,0.58) (4.32,-5.80,0.59) (4.34,-5.87,0.69) (4.39,-6.02,0.95) (4.46,-6.25,1.38) (4.55,-6.50,1.94) (4.66,-6.74,2.60) (4.76,-6.91,3.25) (4.84,-7.01,3.83) (4.90,-7.06,4.25) (4.94,-7.07,4.49) (4.95,-7.08,4.57) (4.95,-7.08,4.58)};
\addplot3[only marks,mark=*,mark size=1.1pt,fill=white,draw=black] coordinates {(3.50,5.25,-1.92)};
\addplot3[black,line width=1.1pt,-{Stealth[length=4pt]}] coordinates {(6.00,4.58,-1.27) (6.00,4.56,-1.29) (5.99,4.42,-1.37) (5.97,4.11,-1.55) (5.94,3.63,-1.80) (5.89,3.03,-2.05) (5.84,2.38,-2.26) (5.79,1.78,-2.41) (5.74,1.31,-2.49) (5.71,1.03,-2.52) (5.70,0.92,-2.53) (5.70,0.91,-2.53) (5.70,0.86,-2.53) (5.68,0.67,-2.55) (5.64,0.31,-2.56) (5.58,-0.21,-2.55) (5.50,-0.83,-2.49) (5.41,-1.48,-2.37) (5.32,-2.09,-2.21) (5.24,-2.58,-2.04) (5.18,-2.92,-1.91) (5.15,-3.09,-1.83) (5.15,-3.14,-1.80) (5.14,-3.15,-1.80) (5.13,-3.23,-1.77) (5.09,-3.44,-1.66) (5.03,-3.79,-1.46) (4.93,-4.26,-1.16) (4.82,-4.77,-0.78) (4.71,-5.26,-0.34) (4.60,-5.68,0.10) (4.52,-5.98,0.47) (4.47,-6.17,0.72) (4.44,-6.26,0.85) (4.44,-6.27,0.87) (4.43,-6.29,0.88) (4.41,-6.35,0.98) (4.37,-6.50,1.22) (4.29,-6.73,1.62) (4.20,-6.98,2.14) (4.10,-7.22,2.76) (4.01,-7.41,3.38) (3.94,-7.53,3.95) (3.90,-7.60,4.39) (3.87,-7.63,4.65) (3.86,-7.64,4.76) (3.86,-7.64,4.78)};
\addplot3[only marks,mark=*,mark size=1.1pt,fill=white,draw=black] coordinates {(6.00,4.58,-1.27)};
\addplot3[black,line width=1.1pt,-{Stealth[length=4pt]}] coordinates {(8.50,4.96,-1.89) (8.50,4.93,-1.91) (8.48,4.79,-2.02) (8.46,4.48,-2.25) (8.43,4.00,-2.56) (8.40,3.38,-2.90) (8.39,2.71,-3.21) (8.40,2.10,-3.43) (8.41,1.62,-3.57) (8.42,1.34,-3.64) (8.43,1.25,-3.66) (8.43,1.24,-3.66) (8.43,1.17,-3.68) (8.44,0.94,-3.72) (8.47,0.51,-3.79) (8.53,-0.08,-3.84) (8.61,-0.78,-3.86) (8.72,-1.49,-3.82) (8.83,-2.14,-3.73) (8.94,-2.64,-3.62) (9.01,-2.95,-3.54) (9.05,-3.09,-3.50) (9.05,-3.11,-3.49) (9.06,-3.14,-3.49) (9.09,-3.27,-3.44) (9.17,-3.55,-3.34) (9.30,-3.99,-3.17) (9.49,-4.54,-2.91) (9.72,-5.12,-2.56) (9.97,-5.68,-2.17) (10.22,-6.15,-1.77) (10.43,-6.51,-1.42) (10.57,-6.73,-1.18) (10.65,-6.84,-1.05) (10.66,-6.86,-1.02) (10.67,-6.87,-1.02) (10.72,-6.94,-0.93) (10.84,-7.11,-0.72) (11.06,-7.36,-0.34) (11.34,-7.67,0.17) (11.67,-7.96,0.78) (12.00,-8.19,1.41) (12.29,-8.34,1.98) (12.50,-8.43,2.42) (12.62,-8.47,2.68) (12.66,-8.48,2.77) (12.66,-8.48,2.78)};
\addplot3[only marks,mark=*,mark size=1.1pt,fill=white,draw=black] coordinates {(8.50,4.96,-1.89)};\end{axis}\end{tikzpicture}\\[1mm]
\begin{tikzpicture}\begin{axis}[width=0.36\textwidth,height=4.3cm,tick label style={font=\scriptsize},title style={font=\footnotesize,at={(0,1.04)},anchor=south west},axis x line*=bottom,axis y line*=left,axis line style={black!60},tick style={black!60},tick align=outside,clip=false,title={\textbf{e}\enspace Steps completed},xmin=.4,xmax=4.6,xtick={1,...,4},xticklabels={f\strut,j\strut,l\strut,w\strut},ytick={0,3,6,9,12},ymin=0,ymax=13.5]\addplot[only marks,mark=*,mark size=1.9pt,draw=black,fill=white,line width=.6pt] coordinates {(0.84,6.00) (1.00,6.00) (1.16,6.00) (2.00,3.00)};\addplot[only marks,mark=*,mark size=1.9pt,draw=black,fill=black,line width=.6pt] coordinates {(1.84,12.00) (2.16,12.00) (2.84,12.00) (3.00,12.00) (3.16,12.00) (3.84,12.00) (4.00,12.00) (4.16,12.00)};\end{axis}\end{tikzpicture}\hfill
\begin{tikzpicture}\begin{axis}[width=0.36\textwidth,height=4.3cm,tick label style={font=\scriptsize},title style={font=\footnotesize,at={(0,1.04)},anchor=south west},axis x line*=bottom,axis y line*=left,axis line style={black!60},tick style={black!60},tick align=outside,clip=false,title={\textbf{f}\enspace Start of bite: mm from wound middle},xmin=.4,xmax=4.6,xtick={1,...,4},xticklabels={f\strut,j\strut,l\strut,w\strut},ymin=0,ymax=7]\addplot[only marks,mark=*,mark size=1.9pt,draw=black,fill=white,line width=.6pt] coordinates {(1.16,5.25)};\addplot[only marks,mark=*,mark size=1.9pt,draw=black,fill=black,line width=.6pt] coordinates {(1.84,4.28) (2.16,5.05) (2.84,4.67) (3.00,4.53) (3.16,4.62) (3.84,5.25) (4.00,4.58) (4.16,4.96)};\draw[black!35] (axis cs:.4,4.7)--(axis cs:4.6,4.7);\end{axis}\end{tikzpicture}\hfill
\begin{tikzpicture}\begin{axis}[width=0.36\textwidth,height=4.3cm,tick label style={font=\scriptsize},title style={font=\footnotesize,at={(0,1.04)},anchor=south west},axis x line*=bottom,axis y line*=left,axis line style={black!60},tick style={black!60},tick align=outside,clip=false,title={\textbf{g}\enspace Start of bite: mm above lip crest},xmin=.4,xmax=4.6,xtick={1,...,4},xticklabels={f\strut,j\strut,l\strut,w\strut},ymin=-4,ymax=5]\addplot[only marks,mark=*,mark size=1.9pt,draw=black,fill=white,line width=.6pt] coordinates {(1.16,-1.32)};\addplot[only marks,mark=*,mark size=1.9pt,draw=black,fill=black,line width=.6pt] coordinates {(1.84,-0.34) (2.16,-2.58) (2.84,-1.63) (3.00,-1.30) (3.16,-1.27) (3.84,-1.92) (4.00,-1.27) (4.16,-1.89)};\draw[black!35] (axis cs:.4,0)--(axis cs:4.6,0);\node[font=\tiny,text=black!60,anchor=north west] at (axis cs:.5,0) {crest};\end{axis}\end{tikzpicture}
\caption{Four versions of the written experience on the same three scenes, with the same simulator, pictures, model and budget; only instructions, tools and checks differ. (a--d)~Path of the needle tip that follows from the trajectories the agent wrote for the drive, over the two wound lips (grey), the runs side by side; circle: start, arrow: tip leaves the far lip. (e)~Steps completed. (f,\,g)~Start of every drive; grey lines: outer foot and crest of the lip. Two runs of version~f and one of version~j ended before a drive and have no path. Filled: all twelve steps completed; open: not completed.}\label{fig:dev}\end{figure*}

%% file: evalfig.tex
\begin{figure}[t]\centering
\begin{tikzpicture}\begin{axis}[width=0.62\textwidth,height=7cm,colormap={lip}{gray=(0.62) gray=(0.93)},view={62}{18},xmin=0,xmax=26,ymin=-10,ymax=8,zmin=-9.5,zmax=8,axis lines=none,clip=false,title={},title style={font=\footnotesize,align=center,at={(0.5,0.86)},anchor=south}]
\addplot3[surf,shader=interp,opacity=.75,mesh/rows=2] table {
0 -7.0 -8.50
0 -6.65 -8.50
0 -6.3 -8.50
0 -5.95 -8.50
0 -5.6 -8.50
0 -5.25 -8.50
0 -4.9 -8.50
0 -4.7 -8.50
0 -4.55 -6.41
0 -4.2 -3.03
0 -3.85 -1.21
0 -3.5 -0.36
0 -3.15 -0.06
0 -2.8 -0.00
0 -2.5 -0.00
0 -2.45 -0.00
0 -2.1 -0.01
0 -1.75 -0.11
0 -1.4 -0.53
0 -1.05 -1.60
0 -0.7 -3.81
0 -0.35 -7.75
0 -0.3 -8.50
0 0.0 -8.50
0 0.3 -8.50
0 0.35 -7.75
0 0.7 -3.81
0 1.05 -1.60
0 1.4 -0.53
0 1.75 -0.11
0 2.1 -0.01
0 2.45 -0.00
0 2.5 -0.00
0 2.8 -0.00
0 3.15 -0.06
0 3.5 -0.36
0 3.85 -1.21
0 4.2 -3.03
0 4.55 -6.41
0 4.7 -8.50
0 4.9 -8.50
0 5.25 -8.50
0 5.6 -8.50
0 5.95 -8.50
0 6.3 -8.50
0 6.65 -8.50
0 7.0 -8.50

26 -7.0 -8.50
26 -6.65 -8.50
26 -6.3 -8.50
26 -5.95 -8.50
26 -5.6 -8.50
26 -5.25 -8.50
26 -4.9 -8.50
26 -4.7 -8.50
26 -4.55 -6.41
26 -4.2 -3.03
26 -3.85 -1.21
26 -3.5 -0.36
26 -3.15 -0.06
26 -2.8 -0.00
26 -2.5 -0.00
26 -2.45 -0.00
26 -2.1 -0.01
26 -1.75 -0.11
26 -1.4 -0.53
26 -1.05 -1.60
26 -0.7 -3.81
26 -0.35 -7.75
26 -0.3 -8.50
26 0.0 -8.50
26 0.3 -8.50
26 0.35 -7.75
26 0.7 -3.81
26 1.05 -1.60
26 1.4 -0.53
26 1.75 -0.11
26 2.1 -0.01
26 2.45 -0.00
26 2.5 -0.00
26 2.8 -0.00
26 3.15 -0.06
26 3.5 -0.36
26 3.85 -1.21
26 4.2 -3.03
26 4.55 -6.41
26 4.7 -8.50
26 4.9 -8.50
26 5.25 -8.50
26 5.6 -8.50
26 5.95 -8.50
26 6.3 -8.50
26 6.65 -8.50
26 7.0 -8.50
};
\addplot3[black!45,line width=.4pt] coordinates {(0,-7.0,-8.50) (0,-6.65,-8.50) (0,-6.3,-8.50) (0,-5.95,-8.50) (0,-5.6,-8.50) (0,-5.25,-8.50) (0,-4.9,-8.50) (0,-4.7,-8.50) (0,-4.55,-6.41) (0,-4.2,-3.03) (0,-3.85,-1.21) (0,-3.5,-0.36) (0,-3.15,-0.06) (0,-2.8,-0.00) (0,-2.5,-0.00) (0,-2.45,-0.00) (0,-2.1,-0.01) (0,-1.75,-0.11) (0,-1.4,-0.53) (0,-1.05,-1.60) (0,-0.7,-3.81) (0,-0.35,-7.75) (0,-0.3,-8.50) (0,0.0,-8.50) (0,0.3,-8.50) (0,0.35,-7.75) (0,0.7,-3.81) (0,1.05,-1.60) (0,1.4,-0.53) (0,1.75,-0.11) (0,2.1,-0.01) (0,2.45,-0.00) (0,2.5,-0.00) (0,2.8,-0.00) (0,3.15,-0.06) (0,3.5,-0.36) (0,3.85,-1.21) (0,4.2,-3.03) (0,4.55,-6.41) (0,4.7,-8.50) (0,4.9,-8.50) (0,5.25,-8.50) (0,5.6,-8.50) (0,5.95,-8.50) (0,6.3,-8.50) (0,6.65,-8.50) (0,7.0,-8.50)};
\addplot3[black!45,line width=.4pt] coordinates {(26,-7.0,-8.50) (26,-6.65,-8.50) (26,-6.3,-8.50) (26,-5.95,-8.50) (26,-5.6,-8.50) (26,-5.25,-8.50) (26,-4.9,-8.50) (26,-4.7,-8.50) (26,-4.55,-6.41) (26,-4.2,-3.03) (26,-3.85,-1.21) (26,-3.5,-0.36) (26,-3.15,-0.06) (26,-2.8,-0.00) (26,-2.5,-0.00) (26,-2.45,-0.00) (26,-2.1,-0.01) (26,-1.75,-0.11) (26,-1.4,-0.53) (26,-1.05,-1.60) (26,-0.7,-3.81) (26,-0.35,-7.75) (26,-0.3,-8.50) (26,0.0,-8.50) (26,0.3,-8.50) (26,0.35,-7.75) (26,0.7,-3.81) (26,1.05,-1.60) (26,1.4,-0.53) (26,1.75,-0.11) (26,2.1,-0.01) (26,2.45,-0.00) (26,2.5,-0.00) (26,2.8,-0.00) (26,3.15,-0.06) (26,3.5,-0.36) (26,3.85,-1.21) (26,4.2,-3.03) (26,4.55,-6.41) (26,4.7,-8.50) (26,4.9,-8.50) (26,5.25,-8.50) (26,5.6,-8.50) (26,5.95,-8.50) (26,6.3,-8.50) (26,6.65,-8.50) (26,7.0,-8.50)};
\addplot3[black,line width=1.1pt,-{Stealth[length=4pt]}] coordinates {(1.50,4.42,-1.60) (1.50,4.39,-1.61) (1.48,4.21,-1.71) (1.45,3.82,-1.90) (1.40,3.23,-2.14) (1.35,2.53,-2.36) (1.31,1.82,-2.51) (1.27,1.23,-2.59) (1.25,0.84,-2.61) (1.25,0.68,-2.62) (1.25,0.66,-2.62) (1.24,0.62,-2.62) (1.24,0.46,-2.62) (1.22,0.12,-2.62) (1.20,-0.37,-2.58) (1.18,-0.98,-2.49) (1.17,-1.63,-2.35) (1.16,-2.25,-2.15) (1.16,-2.76,-1.95) (1.16,-3.13,-1.78) (1.16,-3.33,-1.68) (1.17,-3.40,-1.64) (1.17,-3.41,-1.64) (1.17,-3.46,-1.61) (1.17,-3.63,-1.51) (1.18,-3.95,-1.32) (1.19,-4.38,-1.02) (1.22,-4.87,-0.62) (1.26,-5.36,-0.16) (1.30,-5.78,0.31) (1.35,-6.10,0.72) (1.38,-6.31,1.02) (1.40,-6.41,1.19) (1.40,-6.44,1.23) (1.40,-6.45,1.24) (1.41,-6.49,1.31) (1.44,-6.61,1.51) (1.48,-6.80,1.87) (1.54,-7.03,2.37) (1.63,-7.25,2.98) (1.72,-7.43,3.62) (1.80,-7.54,4.22) (1.88,-7.60,4.70) (1.93,-7.62,5.03) (1.95,-7.63,5.19) (1.96,-7.63,5.22) (1.96,-7.63,5.22)};
\addplot3[only marks,mark=*,mark size=1.1pt,fill=white,draw=black] coordinates {(1.50,4.42,-1.60)};
\addplot3[black,line width=1.1pt,-{Stealth[length=4pt]}] coordinates {(3.59,5.10,-0.60) (3.59,5.07,-0.63) (3.57,4.90,-0.76) (3.52,4.54,-1.03) (3.45,3.98,-1.38) (3.37,3.30,-1.73) (3.30,2.62,-2.01) (3.23,2.06,-2.18) (3.20,1.70,-2.27) (3.18,1.57,-2.30) (3.18,1.56,-2.30) (3.18,1.50,-2.31) (3.15,1.30,-2.35) (3.11,0.92,-2.41) (3.06,0.38,-2.46) (2.99,-0.28,-2.46) (2.92,-0.97,-2.42) (2.86,-1.60,-2.32) (2.81,-2.11,-2.21) (2.78,-2.44,-2.11) (2.76,-2.61,-2.06) (2.76,-2.64,-2.05) (2.76,-2.66,-2.04) (2.74,-2.78,-2.00) (2.72,-3.06,-1.90) (2.68,-3.51,-1.70) (2.63,-4.09,-1.41) (2.58,-4.70,-1.02) (2.54,-5.28,-0.58) (2.52,-5.75,-0.16) (2.50,-6.09,0.19) (2.49,-6.28,0.40) (2.49,-6.35,0.49) (2.49,-6.36,0.50) (2.49,-6.39,0.53) (2.49,-6.50,0.67) (2.48,-6.71,0.95) (2.48,-7.01,1.39) (2.49,-7.33,1.96) (2.51,-7.64,2.63) (2.54,-7.89,3.32) (2.58,-8.06,3.96) (2.62,-8.16,4.48) (2.65,-8.21,4.83) (2.67,-8.23,5.00) (2.67,-8.23,5.04) (2.67,-8.23,5.04)};
\addplot3[only marks,mark=*,mark size=1.1pt,fill=white,draw=black] coordinates {(3.59,5.10,-0.60)};
\addplot3[black,line width=1.1pt,-{Stealth[length=4pt]}] coordinates {(5.68,4.80,-1.89) (5.68,4.77,-1.91) (5.67,4.60,-2.03) (5.66,4.23,-2.26) (5.63,3.67,-2.57) (5.61,3.00,-2.86) (5.60,2.31,-3.09) (5.59,1.72,-3.24) (5.59,1.34,-3.31) (5.59,1.18,-3.33) (5.59,1.15,-3.34) (5.59,1.12,-3.34) (5.59,0.96,-3.36) (5.59,0.62,-3.39) (5.59,0.13,-3.41) (5.60,-0.49,-3.39) (5.61,-1.16,-3.32) (5.63,-1.79,-3.19) (5.65,-2.33,-3.05) (5.67,-2.71,-2.92) (5.69,-2.92,-2.84) (5.69,-3.00,-2.81) (5.69,-3.01,-2.81) (5.69,-3.06,-2.79) (5.70,-3.24,-2.71) (5.73,-3.58,-2.55) (5.77,-4.04,-2.30) (5.82,-4.57,-1.95) (5.88,-5.11,-1.55) (5.94,-5.57,-1.13) (6.00,-5.94,-0.75) (6.04,-6.18,-0.47) (6.06,-6.30,-0.32) (6.07,-6.33,-0.28) (6.07,-6.34,-0.27) (6.08,-6.39,-0.21) (6.11,-6.53,-0.02) (6.16,-6.75,0.32) (6.23,-7.03,0.79) (6.32,-7.32,1.37) (6.41,-7.56,1.99) (6.50,-7.74,2.58) (6.57,-7.85,3.06) (6.62,-7.91,3.38) (6.64,-7.93,3.54) (6.65,-7.93,3.57) (6.65,-7.93,3.57)};
\addplot3[only marks,mark=*,mark size=1.1pt,fill=white,draw=black] coordinates {(5.68,4.80,-1.89)};
\addplot3[black,line width=1.1pt,-{Stealth[length=4pt]}] coordinates {(7.77,4.68,-1.93) (7.77,4.65,-1.95) (7.78,4.51,-2.05) (7.78,4.18,-2.26) (7.79,3.68,-2.56) (7.81,3.04,-2.87) (7.84,2.35,-3.13) (7.86,1.71,-3.33) (7.88,1.21,-3.44) (7.90,0.90,-3.49) (7.90,0.79,-3.51) (7.91,0.78,-3.51) (7.91,0.72,-3.52) (7.92,0.52,-3.54) (7.94,0.13,-3.58) (7.98,-0.44,-3.60) (8.02,-1.12,-3.57) (8.07,-1.84,-3.48) (8.13,-2.51,-3.34) (8.18,-3.05,-3.19) (8.21,-3.43,-3.06) (8.23,-3.62,-2.99) (8.24,-3.68,-2.97) (8.24,-3.69,-2.97) (8.25,-3.77,-2.93) (8.27,-4.01,-2.83) (8.32,-4.41,-2.64) (8.38,-4.93,-2.34) (8.46,-5.51,-1.95) (8.54,-6.08,-1.50) (8.62,-6.56,-1.06) (8.68,-6.92,-0.67) (8.73,-7.14,-0.41) (8.75,-7.24,-0.29) (8.75,-7.26,-0.26) (8.75,-7.27,-0.25) (8.77,-7.35,-0.14) (8.80,-7.53,0.11) (8.86,-7.80,0.52) (8.94,-8.11,1.07) (9.03,-8.41,1.72) (9.11,-8.65,2.39) (9.17,-8.82,2.99) (9.22,-8.92,3.46) (9.25,-8.97,3.75) (9.26,-8.99,3.87) (9.26,-8.99,3.88)};
\addplot3[only marks,mark=*,mark size=1.1pt,fill=white,draw=black] coordinates {(7.77,4.68,-1.93)};
\addplot3[black,line width=1.1pt,-{Stealth[length=4pt]}] coordinates {(9.86,4.95,-1.99) (9.86,4.93,-2.01) (9.85,4.79,-2.09) (9.84,4.47,-2.27) (9.82,3.97,-2.51) (9.80,3.35,-2.76) (9.78,2.67,-2.96) (9.77,2.04,-3.10) (9.77,1.55,-3.17) (9.77,1.24,-3.21) (9.77,1.12,-3.21) (9.77,1.11,-3.22) (9.77,1.06,-3.22) (9.77,0.87,-3.23) (9.77,0.50,-3.23) (9.78,-0.04,-3.21) (9.80,-0.69,-3.14) (9.83,-1.38,-3.01) (9.86,-2.02,-2.83) (9.89,-2.54,-2.64) (9.92,-2.89,-2.49) (9.94,-3.07,-2.41) (9.94,-3.12,-2.38) (9.94,-3.13,-2.38) (9.95,-3.21,-2.34) (9.97,-3.44,-2.22) (10.01,-3.82,-2.00) (10.07,-4.31,-1.68) (10.15,-4.85,-1.26) (10.24,-5.36,-0.79) (10.32,-5.78,-0.33) (10.39,-6.09,0.05) (10.44,-6.27,0.31) (10.46,-6.35,0.42) (10.47,-6.36,0.44) (10.47,-6.38,0.46) (10.49,-6.46,0.58) (10.55,-6.63,0.86) (10.63,-6.86,1.30) (10.74,-7.13,1.87) (10.86,-7.36,2.52) (10.99,-7.54,3.17) (11.09,-7.65,3.74) (11.17,-7.70,4.16) (11.21,-7.72,4.41) (11.22,-7.73,4.49) (11.23,-7.73,4.50)};
\addplot3[only marks,mark=*,mark size=1.1pt,fill=white,draw=black] coordinates {(9.86,4.95,-1.99)};
\addplot3[black,line width=1.1pt,-{Stealth[length=4pt]}] coordinates {(14.05,4.78,-2.03) (14.04,4.76,-2.05) (14.02,4.59,-2.14) (13.97,4.24,-2.33) (13.90,3.69,-2.57) (13.82,3.01,-2.82) (13.75,2.29,-3.02) (13.69,1.65,-3.14) (13.66,1.17,-3.19) (13.64,0.91,-3.21) (13.64,0.84,-3.22) (13.64,0.82,-3.22) (13.63,0.72,-3.22) (13.61,0.43,-3.23) (13.59,-0.05,-3.22) (13.57,-0.70,-3.17) (13.56,-1.43,-3.05) (13.57,-2.14,-2.87) (13.58,-2.74,-2.66) (13.61,-3.18,-2.48) (13.62,-3.43,-2.37) (13.63,-3.51,-2.33) (13.63,-3.52,-2.33) (13.63,-3.59,-2.29) (13.65,-3.80,-2.18) (13.69,-4.19,-1.96) (13.75,-4.70,-1.63) (13.84,-5.27,-1.19) (13.95,-5.81,-0.69) (14.07,-6.26,-0.20) (14.18,-6.58,0.19) (14.24,-6.77,0.45) (14.27,-6.84,0.55) (14.28,-6.85,0.56) (14.28,-6.87,0.59) (14.32,-6.95,0.72) (14.40,-7.12,1.00) (14.52,-7.36,1.43) (14.69,-7.63,2.01) (14.90,-7.87,2.69) (15.12,-8.06,3.40) (15.33,-8.18,4.07) (15.51,-8.23,4.64) (15.64,-8.25,5.06) (15.72,-8.24,5.31) (15.75,-8.24,5.40) (15.75,-8.24,5.41)};
\addplot3[only marks,mark=*,mark size=1.1pt,fill=white,draw=black] coordinates {(14.05,4.78,-2.03)};
\addplot3[black,line width=1.1pt,-{Stealth[length=4pt]}] coordinates {(16.14,4.68,-1.40) (16.14,4.66,-1.41) (16.15,4.53,-1.49) (16.16,4.26,-1.64) (16.18,3.83,-1.87) (16.21,3.27,-2.11) (16.23,2.64,-2.33) (16.24,2.03,-2.49) (16.24,1.50,-2.60) (16.24,1.12,-2.65) (16.23,0.92,-2.67) (16.23,0.86,-2.67) (16.23,0.85,-2.67) (16.23,0.76,-2.68) (16.23,0.50,-2.70) (16.22,0.04,-2.70) (16.19,-0.57,-2.67) (16.15,-1.26,-2.58) (16.10,-1.95,-2.43) (16.04,-2.55,-2.25) (15.99,-2.99,-2.08) (15.96,-3.26,-1.97) (15.95,-3.36,-1.92) (15.95,-3.37,-1.92) (15.94,-3.42,-1.90) (15.92,-3.59,-1.82) (15.87,-3.92,-1.64) (15.79,-4.39,-1.35) (15.68,-4.94,-0.96) (15.55,-5.48,-0.51) (15.42,-5.94,-0.04) (15.30,-6.29,0.37) (15.22,-6.51,0.65) (15.18,-6.61,0.79) (15.18,-6.63,0.82) (15.17,-6.64,0.84) (15.14,-6.71,0.94) (15.07,-6.88,1.19) (14.95,-7.12,1.62) (14.80,-7.39,2.18) (14.62,-7.64,2.83) (14.45,-7.82,3.49) (14.30,-7.94,4.07) (14.19,-8.00,4.49) (14.13,-8.02,4.74) (14.11,-8.03,4.81) (14.11,-8.03,4.82)};
\addplot3[only marks,mark=*,mark size=1.1pt,fill=white,draw=black] coordinates {(16.14,4.68,-1.40)};
\addplot3[black!70,line width=.6pt,-{Stealth[length=4pt]}] coordinates {(18.23,5.47,-2.63) (18.22,5.43,-2.65) (18.21,5.20,-2.76) (18.18,4.72,-2.97) (18.14,4.02,-3.21) (18.11,3.21,-3.41) (18.10,2.44,-3.52) (18.09,1.85,-3.56) (18.09,1.53,-3.57) (18.09,1.45,-3.57) (18.09,1.43,-3.57) (18.09,1.31,-3.57) (18.09,1.01,-3.55) (18.10,0.50,-3.51) (18.12,-0.16,-3.40) (18.16,-0.88,-3.22) (18.20,-1.57,-2.99) (18.25,-2.14,-2.74) (18.29,-2.54,-2.54) (18.31,-2.75,-2.43) (18.32,-2.81,-2.39) (18.32,-2.82,-2.39) (18.33,-2.89,-2.35) (18.36,-3.10,-2.22) (18.41,-3.45,-1.98) (18.49,-3.92,-1.62) (18.59,-4.44,-1.15) (18.71,-4.95,-0.62) (18.84,-5.37,-0.08) (18.95,-5.69,0.39) (19.03,-5.89,0.74) (19.07,-6.00,0.93) (19.09,-6.03,0.98) (19.09,-6.03,0.99) (19.10,-6.06,1.05) (19.15,-6.15,1.23) (19.23,-6.30,1.57) (19.35,-6.49,2.06) (19.50,-6.68,2.68) (19.66,-6.83,3.38) (19.83,-6.92,4.08) (19.97,-6.95,4.72) (20.09,-6.93,5.23) (20.16,-6.91,5.58) (20.20,-6.88,5.77) (20.22,-6.88,5.82) (20.22,-6.88,5.82)};
\addplot3[only marks,mark=*,mark size=1.1pt,fill=white,draw=black] coordinates {(18.23,5.47,-2.63)};
\addplot3[black,line width=1.1pt,-{Stealth[length=4pt]}] coordinates {(20.32,4.74,-1.56) (20.32,4.71,-1.57) (20.30,4.57,-1.65) (20.27,4.24,-1.81) (20.21,3.74,-2.01) (20.15,3.12,-2.22) (20.07,2.44,-2.38) (20.00,1.81,-2.48) (19.94,1.32,-2.53) (19.90,1.01,-2.54) (19.89,0.89,-2.54) (19.88,0.89,-2.54) (19.87,0.84,-2.54) (19.85,0.66,-2.53) (19.80,0.28,-2.52) (19.73,-0.26,-2.46) (19.64,-0.90,-2.34) (19.54,-1.58,-2.16) (19.45,-2.20,-1.94) (19.38,-2.69,-1.72) (19.32,-3.02,-1.55) (19.30,-3.18,-1.46) (19.29,-3.22,-1.44) (19.29,-3.23,-1.44) (19.27,-3.32,-1.38) (19.23,-3.56,-1.23) (19.17,-3.95,-0.97) (19.08,-4.43,-0.59) (18.99,-4.93,-0.12) (18.90,-5.40,0.39) (18.83,-5.77,0.87) (18.78,-6.03,1.25) (18.75,-6.17,1.48) (18.74,-6.22,1.57) (18.74,-6.23,1.58) (18.73,-6.25,1.63) (18.71,-6.35,1.80) (18.68,-6.52,2.13) (18.63,-6.74,2.64) (18.59,-6.96,3.27) (18.55,-7.14,3.95) (18.53,-7.26,4.60) (18.51,-7.32,5.13) (18.51,-7.33,5.50) (18.51,-7.34,5.68) (18.51,-7.34,5.72) (18.51,-7.34,5.72)};
\addplot3[only marks,mark=*,mark size=1.1pt,fill=white,draw=black] coordinates {(20.32,4.74,-1.56)};
\addplot3[black,line width=1.1pt,-{Stealth[length=4pt]}] coordinates {(22.41,5.25,-1.70) (22.41,5.23,-1.72) (22.41,5.08,-1.81) (22.40,4.75,-1.99) (22.39,4.24,-2.23) (22.39,3.60,-2.47) (22.38,2.91,-2.67) (22.38,2.29,-2.79) (22.38,1.81,-2.85) (22.39,1.53,-2.88) (22.39,1.44,-2.88) (22.39,1.43,-2.89) (22.39,1.36,-2.89) (22.39,1.13,-2.90) (22.39,0.71,-2.89) (22.40,0.13,-2.86) (22.41,-0.55,-2.76) (22.43,-1.24,-2.60) (22.45,-1.85,-2.40) (22.46,-2.32,-2.22) (22.47,-2.61,-2.08) (22.48,-2.74,-2.02) (22.48,-2.76,-2.01) (22.48,-2.78,-2.00) (22.49,-2.92,-1.93) (22.50,-3.22,-1.76) (22.52,-3.66,-1.49) (22.55,-4.18,-1.10) (22.59,-4.72,-0.64) (22.63,-5.19,-0.15) (22.66,-5.55,0.28) (22.69,-5.79,0.61) (22.70,-5.91,0.79) (22.71,-5.95,0.84) (22.71,-5.95,0.84) (22.71,-5.99,0.91) (22.73,-6.12,1.10) (22.75,-6.31,1.45) (22.79,-6.56,1.95) (22.84,-6.81,2.57) (22.89,-7.02,3.24) (22.94,-7.16,3.89) (22.98,-7.24,4.44) (23.01,-7.28,4.85) (23.02,-7.29,5.09) (23.03,-7.29,5.18) (23.03,-7.29,5.18)};
\addplot3[only marks,mark=*,mark size=1.1pt,fill=white,draw=black] coordinates {(22.41,5.25,-1.70)};
\addplot3[black!70,line width=.6pt,-{Stealth[length=4pt]}] coordinates {(24.50,4.80,-0.47) (24.49,4.78,-0.48) (24.46,4.66,-0.59) (24.38,4.39,-0.81) (24.26,3.96,-1.13) (24.14,3.41,-1.47) (24.03,2.80,-1.79) (23.94,2.23,-2.04) (23.88,1.78,-2.20) (23.85,1.50,-2.28) (23.84,1.40,-2.31) (23.84,1.39,-2.32) (23.84,1.34,-2.33) (23.82,1.15,-2.38) (23.79,0.79,-2.46) (23.77,0.27,-2.55) (23.75,-0.36,-2.62) (23.76,-1.04,-2.65) (23.80,-1.68,-2.62) (23.84,-2.21,-2.57) (23.88,-2.58,-2.51) (23.91,-2.77,-2.48) (23.92,-2.83,-2.46) (23.92,-2.84,-2.47) (23.93,-2.92,-2.45) (23.97,-3.15,-2.40) (24.04,-3.55,-2.29) (24.16,-4.08,-2.11) (24.33,-4.67,-1.87) (24.53,-5.26,-1.57) (24.75,-5.76,-1.26) (24.94,-6.14,-0.99) (25.07,-6.38,-0.80) (25.14,-6.49,-0.71) (25.15,-6.51,-0.69) (25.15,-6.54,-0.68) (25.21,-6.62,-0.60) (25.34,-6.82,-0.42) (25.56,-7.12,-0.11) (25.86,-7.48,0.31) (26.23,-7.83,0.81) (26.61,-8.13,1.34) (26.96,-8.35,1.82) (27.24,-8.49,2.20) (27.40,-8.56,2.43) (27.47,-8.59,2.53) (27.48,-8.59,2.54)};
\addplot3[only marks,mark=*,mark size=1.1pt,fill=white,draw=black] coordinates {(24.50,4.80,-0.47)};\end{axis}\end{tikzpicture}
\caption{Needle-tip paths in the evaluation, one run per scene, from the trajectories the agent wrote; the runs are drawn side by side over one pair of lips. Circle: start; arrow: tip leaves the far lip. Thick: all twelve steps completed; thin: not completed. Run 992127 never reached the drive and has no path.}\label{fig:evalpaths}\end{figure}
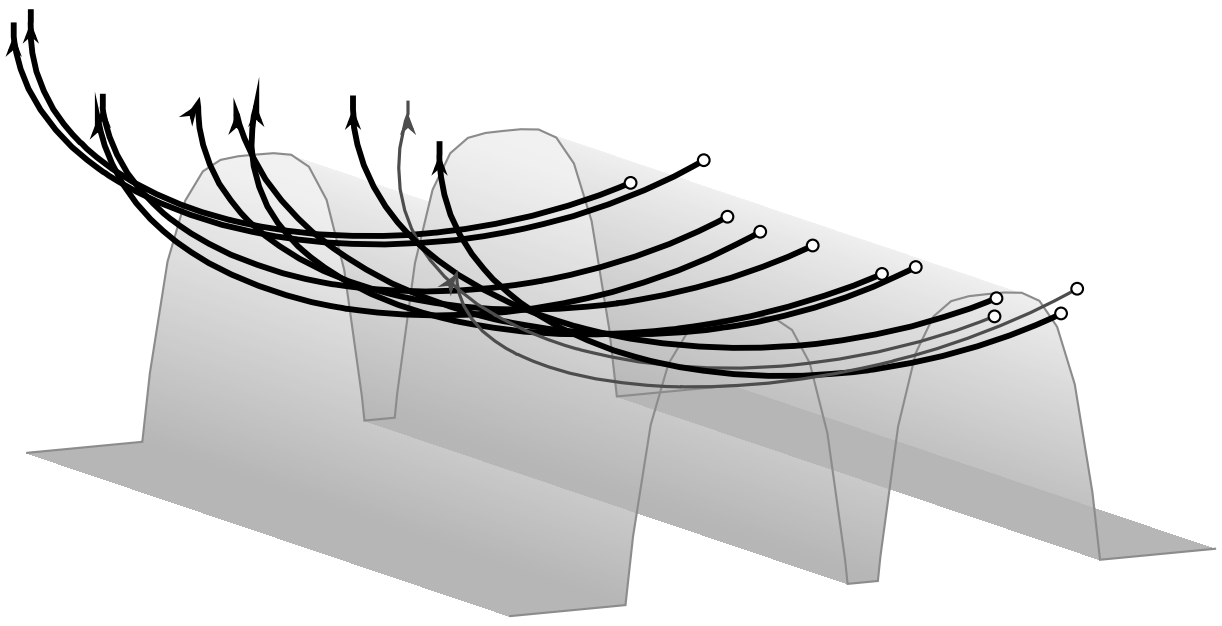

%% file: runs_table.tex
\begin{tabular}{@{}rrllrrr@{}}\toprule Scene & Steps & Clean & Violation & Decisions & Sim (s) & Hours\\\midrule
992226 & 8 & no & thread, unsupported needle, off-site puncture & 167 & 186 & 1.9\\
991450 & 12 & no & thread & 242 & 247 & 1.9\\
992127 & 6 & no & -- & 400 & 360 & 4.0\\
992041 & 12 & yes & -- & 190 & 209 & 1.3\\
992010 & 12 & yes & -- & 245 & 258 & 1.9\\
993069 & 6 & no & -- & 176 & 204 & 1.4\\
992167 & 12 & yes & -- & 250 & 269 & 2.5\\
991216 & 12 & yes & -- & 354 & 428 & 3.3\\
993001 & 12 & yes & -- & 243 & 288 & 1.9\\
992149 & 12 & yes & -- & 257 & 274 & 2.0\\
992277 & 12 & no & thread & 202 & 227 & 1.5\\
990823 & 12 & no & needle--steel & 186 & 206 & 1.5\\
\bottomrule\end{tabular}

%% file: devruns.tex
\begin{tabular}{@{}llrllrr@{}}\toprule Version & Scene & Steps & Veto & Clean & Sim (s) & Hours\\\midrule
a & 990072 & 3 & yes & no & 262 & 4.0\\
b & 990072 & 3 & no & no & 134 & 2.0\\
d & 990072 & 3 & yes & no & 362 & 2.4\\
e & 990072 & 4 & no & no & 344 & 4.0\\
e & 990072 & 6 & no & no & 124 & 1.5\\
f & 990072 & 7 & no & no & 384 & 3.6\\
h & 990072 & 6 & no & no & 152 & 2.5\\
i & 990072 & 3 & no & no & 356 & 3.8\\
j & 990072 & 7 & no & no & 202 & 2.1\\
k & 990072 & 12 & yes & no & 286 & 2.4\\
l & 990072 & 12 & no & yes & 230 & 1.7\\
l & 991019 & 7 & yes & no & 342 & 4.0\\
n & 990072 & 12 & yes & no & 252 & 2.2\\
o & 991019 & 6 & yes & no & 237 & 2.6\\
q & 991019 & 11 & yes & no & 256 & 3.0\\
r & 991019 & 12 & yes & no & 224 & 2.1\\
u & 990072 & 12 & no & yes & 252 & 2.2\\
v & 991019 & 6 & yes & no & 331 & 3.5\\
w & 991019 & 12 & no & yes & 205 & 2.4\\
\bottomrule\end{tabular}

%% file: cmp_table.tex
\begin{tabular}{@{}lrrl>{\raggedright\arraybackslash}p{2.6cm}r@{}}\toprule Version & Scene & Steps & Clean & Violation & Decisions\\\midrule
f & 992067 & 6 & no & needle--steel, thread, unsupported needle & 400\\
f & 993039 & 6 & no & thread, off-site puncture & 250\\
f & 991780 & 6 & no & unsupported needle, off-site puncture & 400\\
j & 992067 & 3 & no & off-site puncture & 26\\
j & 993039 & 12 & no & thread & 240\\
j & 991780 & 12 & no & needle--steel, thread, unsupported needle, off-site puncture & 345\\
l & 992067 & 12 & no & thread & 298\\
l & 993039 & 12 & no & thread & 246\\
l & 991780 & 12 & no & unsupported needle, off-site puncture & 265\\
w & 992067 & 12 & no & thread & 223\\
w & 993039 & 12 & yes & -- & 224\\
w & 991780 & 12 & no & off-site puncture & 172\\
\bottomrule\end{tabular}